\documentclass[10pt,journal,compsoc]{IEEEtran}
\usepackage{amsmath,amssymb,amsfonts}
\usepackage{algorithmic}
\usepackage{algorithm}
\usepackage{ragged2e}
\usepackage{array}
\usepackage[table]{xcolor}
\definecolor{lightgreen}{rgb}{0.88, 1, 0.88}
\usepackage{booktabs}
\definecolor{DeltaGray}{RGB}{105,105,105}
\newcommand{\chg}[1]{%
  {\footnotesize\textcolor{DeltaGray}{\scriptsize(#1)}}%
}
\newcommand{\bestchg}[1]{%
  {\footnotesize\textbf{\scriptsize(#1)}}%
}
\newcommand{\secondchg}[1]{%
  {\footnotesize\underline{\scriptsize(#1)}}%
}
\usepackage[caption=false,font=normalsize,labelfont=sf,textfont=sf]{subfig}
\usepackage{textcomp}
\usepackage{multirow}
\usepackage{stfloats}
\usepackage{url}
\usepackage{verbatim}
\usepackage{graphicx}
\usepackage{cite}
\usepackage{hyperref}
\usepackage{makecell}

\begin{document}

\title{Advection-Consistent Spatiotemporal Modeling for Event-Based Small Object Detection}

\author{Wen Guo, Fulong Cai, Wuzhou Quan, Junyu Gao, Tianzhu Zhang, and Changsheng Xu,~\IEEEmembership{Fellow,~IEEE}
\thanks{\textit{Corresponding author: Wuzhou Quan.} }
  \thanks{This work was supported in part by the National Natural Science Foundation
of China under Grant No.62672287 and Grant No.62072286 and in part by Shandong Province Graduate Education Innovation Program Project under Grant No.SDYKC2025223}
\thanks{Wen Guo and Fulong Cai are with the School of Information and Electronic Engineering, Shandong Technology and Business University, Yantai 264005, China (e-mail: wguo@sdtbu.edu.cn; 2024410008@sdtbu.edu.cn).}
\thanks{Wuzhou Quan is with Nanjing University of Aeronautics and Astronautics, Nanjing 210016, China (e-mail: q.wuzhou@gmail.com).}
\thanks{Tianzhu Zhang, University of Science and Technology of China, Hefei, Anhui 230052, China. (email: tzzhang@ustc.edu.cn).}
\thanks{Junyu Gao and Changsheng Xu are with State Key Laboratory of Multimodal Artificial
        Intelligence Systems, Institute of Automation, Chinese Academy of Sciences, Beijing 100190, China. (email: junyu.gao@nlpr.ia.ac.cn, csxu@nlpr.ia.ac.cn).}
}

\IEEEtitleabstractindextext{
    \begin{abstract}
        \justifying
        Event cameras enable high-frequency visual perception with microsecond-level temporal resolution, offering advantages for dynamic scenes. 
        For small objects, however, limited spatial support produces sparse and weak event responses that are easily corrupted by noise and background activity.
        The resulting target evidence is often fragmented in space and intermittent in time, although the underlying target motion remains continuous.
        To address this problem, we propose a Physics-inspired Advection-Consistent Transport framework, termed PACT, which formulates event evolution as motion-driven feature transport under a local velocity field.
        Rather than relying solely on local spatiotemporal aggregation, PACT propagates features along estimated motion trajectories and enforces advection consistency across time.
        This design preserves weak yet motion-consistent target evidence while progressively suppressing background responses that lack persistent transport support.
        Technically, PACT integrates motion-aware feature encoding, advection-based trajectory consistency modeling, and feature reconstruction to recover temporally continuous target structures from sparse event measurements.
        Fine-grained event-level annotations directly support such continuous event modeling, whereas frame-synchronous bounding-box annotations provide target locations only at discrete timestamps.
        To extend PACT to this annotation setting, we further introduce Motion-Consistent Supervision Construction.
        It regards neighboring boxes as discrete observations of continuous target trajectories, extends their temporal support along the estimated trajectories, and uses preliminary PACT predictions to select trajectory-supported candidates.
        In this way, motion continuity establishes temporal correspondence between discrete box observations and the asynchronous event stream.
        Extensive experiments on EV-UAV and ESOD demonstrate that PACT achieves superior detection performance and favorable computational efficiency under both direct event-level and frame-synchronous bounding-box annotations.
        Further analyses verify its temporal continuity and robustness to observation noise, severe event sparsity, and controlled label corruption.
        The code is available at \url{https://github.com/fulongcai/PACT}.
    \end{abstract}
    
    \begin{IEEEkeywords}
        Event cameras, event-based small object detection, advection consistency, temporal continuity, motion-consistent supervision
    \end{IEEEkeywords}
}

\maketitle
\section{Introduction}
\label{sec:intro}

\IEEEPARstart{E}{vent} cameras respond asynchronously to changes in scene brightness, producing measurements with microsecond-level temporal resolution and a wide dynamic range \cite{lichtsteiner2008temporal,gallego2022survey}.
These properties make event cameras particularly effective for capturing rapid scene dynamics and fine-grained temporal variations driven by brightness changes, which are difficult to observe with traditional frame-based cameras \cite{kim2016realtime,pan2022high}. 
Instead of being a sequence of images, an event stream can be interpreted as a spatiotemporal signal whose structure evolves continuously over time.  
The resulting event stream preserves fine temporal information, but its measurements are sparse, irregular, and sensitive to noise \cite{shariff2024event}.

\begin{figure}[t!]
\centering
\includegraphics[width=\columnwidth]{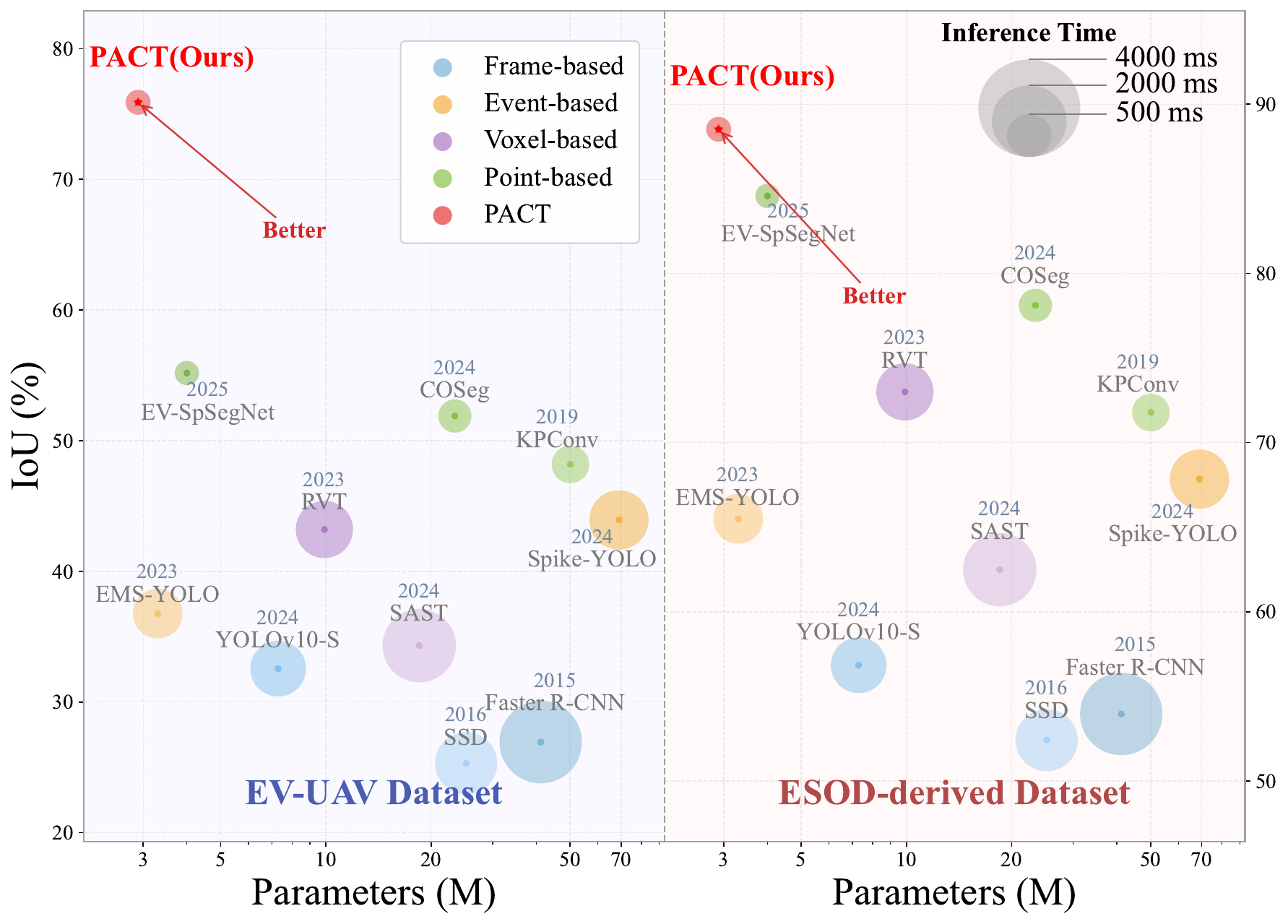}
\caption{
Comparison of performance and efficiency on the EV-UAV dataset~\cite{chen2025event} and ESOD~\cite{esod}.
The x-axis denotes the number of parameters and is shown on a logarithmic scale, while the y-axis reports IoU with a separate range for each panel.
Bubble area represents the end-to-end inference time under each method's native event representation, with smaller bubbles indicating faster inference.
Methods from the same family are shown in similar color tones, and PACT is highlighted in red.
Points closer to the upper-left corner with smaller bubbles provide a better balance among detection performance, model compactness, and inference efficiency.
}
\label{fig:intro_perf}
\end{figure}

Event responses from small or low-contrast targets are often fragmented in space and intermittent in time, even when their motion follows coherent kinematic patterns, especially under strong background activity and noise \cite{mondal2021moving}. 
Reliable detection therefore depends on establishing temporal correspondence across these fragmented responses.

Existing approaches generally follow two paradigms. 
Frame-based pipelines first aggregate asynchronous events into static representations \cite{Maqueda2018event,mitrokhin2020learning,yang2022querydet,torbunov2025evrtdetr}. 
This aggregation compresses the temporal evolution of event responses and can weaken the motion cues that distinguish small targets from background activity.
Alternatively, Spiking Neural Networks and other temporal architectures model temporal dependencies through neuronal dynamics, recurrent states, or learned temporal interactions \cite{neftci2019surrogate,su2023deep,luo2024integer,cordone2022object}. 
These approaches retain temporal information more explicitly, but the associations among event responses are still mainly inferred from local observations or learned statistical correlations. 
When target responses become sparse, such associations may be difficult to maintain.

The event observations of a small target may be intermittent, while its underlying physical motion remains continuous. 
Over short intervals, responses generated by the same target follow coherent displacement along its trajectory, whereas random triggers lack persistent motion support \cite{gallego2022survey,hamann2025etap}. 
This motion continuity provides a natural temporal constraint for associating fragmented target responses.

We model this continuity using first-order advection as a local physics-inspired approximation.
Over short time scales, motion-aligned feature evolution is approximated by transport under a local velocity field \cite{gallego2018unifying,benosman2014event,zhu2019unsupervised}, while higher-order effects such as deformation or acceleration are neglected.
Under this approximation, responses generated by the same moving target are encouraged to remain coherent after transport along a consistent local velocity field.

\begin{figure*}[thpb]
  \centering
  \includegraphics[width=0.95\textwidth]{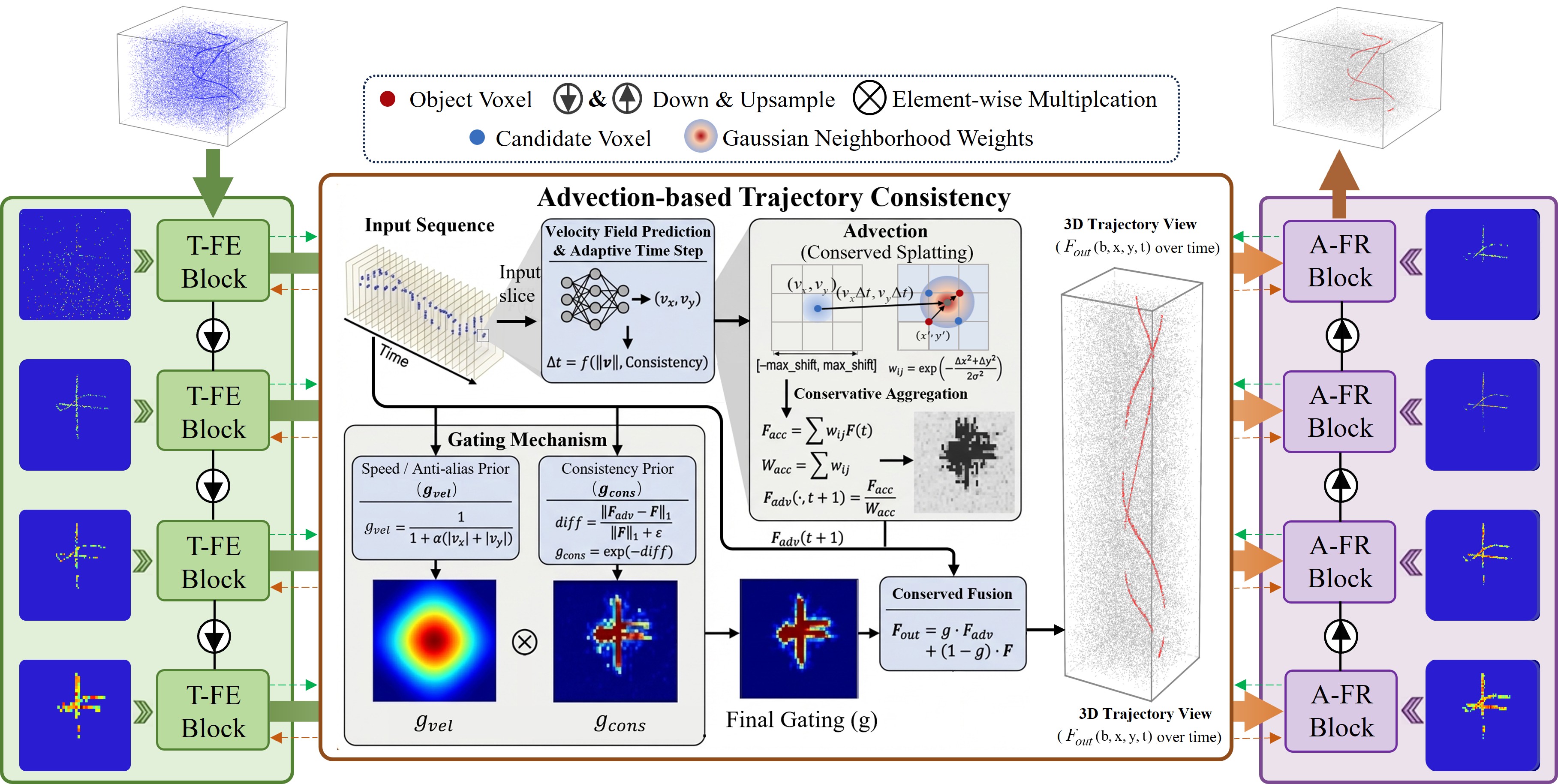}
  \caption{Overall architecture of PACT. 
  The encoder stacks four T-FE modules.
ATC estimates velocity fields and consistency scores at each scale.
The decoder uses four A-FR modules with skip fusion to reconstruct temporally continuous trajectories.}
  \label{fig:overall}
\end{figure*}

Based on this formulation, we introduce an advection-consistency constraint to explicitly model the temporal transport of event responses. 
Responses consistent with the estimated transport field are progressively aligned and accumulated, providing continuous support for weak target structures.

Building upon this formulation, we propose \textbf{PACT}, a framework that leverages a \underline{P}hysics-inspired \underline{A}dvection-\underline{C}onsistent \underline{T}ransport mechanism to maintain weak yet motion-consistent event structures. 
The overall architecture of our PACT is illustrated in Fig.~\ref{fig:overall}. 
PACT consists of three complementary components that work in concert. 
The Trajectory-Constrained Feature Encoding (T-FE) module distills motion-aware features from sparse event measurements to support trajectory reasoning. 
The Advection-based Trajectory Consistency (ATC) module estimates a locally consistent velocity field, supervised by a trajectory-consistent velocity loss, and enforces temporal coherence via advection consistency. 
Finally, the Advection-Consistent Feature Reconstruction (A-FR) module aligns and reconstructs features along the estimated velocity field, turning fragmented responses into continuous trajectory structures while progressively suppressing background clutter that lacks consistent transport support.

Fine-grained event-level annotations directly support continuous event modeling, but require substantially finer temporal labeling. 
Frame-synchronous bounding-box annotations are commonly available in event-based detection datasets and describe target locations at discrete timestamps. 
Applying motion-continuous event modeling under this annotation setting requires linking these discrete observations to the asynchronous event stream over time.

We regard neighboring frame-synchronous boxes as discrete observations of a continuous target trajectory. 
Based on this relation, we introduce Motion-Consistent Supervision Construction. 
It associates box annotations with asynchronous events, extends supervision along the target trajectory, and uses preliminary PACT predictions to select trajectory-supported candidates. 
This allows PACT to operate under frame-synchronous bounding-box supervision while preserving the same motion-continuity principle used for event-response modeling. 
We evaluate PACT with direct event-level supervision on EV-UAV~\cite{chen2025event} and with frame-synchronous bounding-box supervision on ESOD~\cite{esod}. 
The overall performance and efficiency on EV-UAV and ESOD datasets are summarized in Fig.~\ref{fig:intro_perf}.

In summary, we make the following contributions:

\uppercase\expandafter{\romannumeral1}) We formulate fragmented event responses in event-based small object detection as motion-driven feature transport under a local velocity field, and introduce advection consistency as a prior for preserving weak yet temporally coherent target evidence.

\uppercase\expandafter{\romannumeral2}) We develop \textbf{PACT}, which realizes this formulation through \textbf{T-FE}, \textbf{ATC}, and \textbf{A-FR} for motion-aware feature encoding, advection-consistent transport, and response reconstruction, respectively.

\uppercase\expandafter{\romannumeral3}) We introduce Motion-Consistent Supervision Construction to extend PACT to frame-synchronous bounding-box annotations by establishing temporal correspondence between discrete box observations and asynchronous events through target motion continuity.

\uppercase\expandafter{\romannumeral4}) Extensive experiments on EV-UAV and ESOD demonstrate superior detection performance under both annotation settings, together with improved temporal continuity, robustness to event noise and sparsity, and favorable computational efficiency.

% A preliminary version of this work was published at ECCV 2026~\cite{eccv2026-arxiv}.
% The conference version introduced the advection-consistent formulation and the PACT framework and evaluated them on EV-UAV. 
% The present manuscript extends the conference paper in the following three aspects:
A preliminary version of this work was published at ECCV 2026~\cite{eccv2026-arxiv}.
The conference version studied advection-consistent representation learning under the event-level supervision provided by EV-UAV.
However, commonly used event-based detection datasets provide bounding boxes at discrete timestamps without directly specifying which asynchronous events between annotations belong to the target.
Applying event-level detection to such data therefore requires constructing training supervision consistent with target motion from discrete position observations.
The present manuscript extends the conference paper in the following three aspects:

\uppercase\expandafter{\romannumeral1}) We extend motion-continuity modeling from feature evolution to supervision construction, establishing a unified PACT framework for event-level and frame-synchronous bounding-box supervision. With directly available event-level labels, the framework recovers the conference version as a special case.

\uppercase\expandafter{\romannumeral2}) We extend the evaluation from EV-UAV to ESOD, validating event-level detection under frame-synchronous bounding-box supervision.

\uppercase\expandafter{\romannumeral3}) We add supervision-construction ablations and reliability analyses, alongside further evaluations of temporal continuity, event noise, temporal sparsity, and motion-range sensitivity.

% \uppercase\expandafter{\romannumeral1}) We introduce Motion-Consistent Supervision Construction to extend PACT from direct event-level annotations to frame-synchronous bounding-box annotations.

% \uppercase\expandafter{\romannumeral2}) We extend the evaluation from EV-UAV to ESOD, covering both direct event-level and frame-synchronous bounding-box annotation settings.

% \uppercase\expandafter{\romannumeral3}) We further expand the analysis of event noise, temporal sparsity, motion-range sensitivity, and trajectory-supported supervision construction.

\section{Related Work}

\subsection{Event Representation and Temporal Modeling}

Event cameras produce asynchronous measurements with irregular temporal support, and most learning pipelines first organize them into a representation suitable for neural processing.
Recent studies have also investigated the utilization of asynchronous event information in hybrid vision tasks. EventAid~\cite{duan2025eventaid} provides a comprehensive benchmark for event-aided image and video enhancement, demonstrating the effectiveness of event information in capturing high-frequency visual dynamics.
However, existing representations mainly focus on converting sparse events into learnable inputs, while how to exploit their temporal continuity for small object perception remains insufficiently explored.
Event counts and polarities can be accumulated within a temporal window to form image-like tensors \cite{Maqueda2018event,sui2026adaptive}, while time surfaces retain the recency of activity at each pixel and can be composed hierarchically, as in HOTS \cite{lagorce2016hots}. 
DART summarizes local event distributions with log-polar bins, and learned representations optimize the event-to-grid mapping together with the downstream task \cite{ramesh2020dart,gehrig2019end}. 
TORE volumes preserve several recent timestamps at each pixel, whereas reconstruction methods such as E2VID recover intensity sequences before applying frame-based models \cite{baldwin2023tore,rebecq2021high}. 
These representations determine which spatial and temporal cues remain after conversion. 
They do not, however, determine whether weak responses observed at different locations and times originate from the same moving target.

Temporal architectures address this association problem by retaining history or exchanging information across event observations. 
RED aggregates successive event tensors through recurrent states, ASTMNet maintains an asynchronous spatiotemporal memory, and state-space models learn temporal dynamics under varying event-processing frequencies \cite{perot2020learning,li2022asynchronous,zubic2024state,mohammadi2025tespec}. 
RVT combines recurrence with local and dilated attention, while GET and SAST adapt feature interaction to sparse event distributions \cite{gehrig2023recurrent,peng2023get,peng2024scene,ahmed2025efficient}. 
Event graph networks establish spatiotemporal neighborhoods between event nodes \cite{bi2019graph,schaefer2022aegnn,dampfhoffer2025graph}, and spiking networks integrate history through neuronal states \cite{zhang2022spiking,su2023deep,luo2024integer,li2026spike,shan2026sdtrack}. 
These models substantially extend temporal context, but their cross-time associations are generally formed through state updates, neighborhood relations, or learned feature similarity. 
For sparse small-target responses, these mechanisms do not explicitly encode an advection-based transport criterion for maintaining temporal correspondence across fragmented observations.
PACT instead makes local displacement part of feature evolution. 
It estimates a velocity field and evaluates whether features remain coherent after transport, thereby preserving motion-supported responses rather than relying only on their local appearance.

\subsection{Event-Based Small-Target Detection}

Event-based small-target detection differs from general event detection because a target may generate only a few events within a neighborhood dominated by background activity. 
The required output granularity is therefore important. 
EV-UAV provides event-level annotations and formulates tiny-UAV detection as sparse event segmentation \cite{chen2025event}. 
Its baseline, EV-SpSegNet, uses a spatiotemporal correlation loss to retain events supported by neighboring responses. 
ESOD instead provides frame-synchronous bounding boxes across different sensors, scenes, and motion conditions \cite{esod}. 
These annotations describe target locations at discrete timestamps, while the underlying event stream evolves asynchronously between consecutive box observations. 
The resulting difference in temporal granularity becomes important when event-level models are applied under frame-synchronous supervision.

Existing methods exploit motion continuity at different stages. 
Detecting Every Object From Events~\cite{zhang2025deoe} investigates object-level perception directly from asynchronous event streams and demonstrates the potential of event cameras for dense object detection.
Event-based moving-object approaches use motion compensation, time surfaces, or event graphs to separate moving regions from background activity \cite{mitrokhin2018event,mitrokhin2020learning,mondal2021moving,hua2026border}. 
EV-SpSegNet imposes local continuity during event classification, whereas SpTopoNet models local and global topological relations among predicted trajectories to reduce fragmentation \cite{continuous_time_segmentation,he2026persistence}. 
These studies show that temporal structure is essential when instantaneous target evidence is weak. 
PACT follows this observation but introduces motion continuity directly into representation evolution. 
Specifically, PACT transports intermediate features along an estimated local velocity field and reconstructs fragmented responses before event-level prediction.
The same motion-continuity principle is further used to connect discrete frame-synchronous box observations with the continuous asynchronous event stream, enabling event-level supervision under this annotation setting.

\subsection{Motion Modeling and Supervision Construction}

Motion estimation from events is commonly formulated through contrast maximization. 
Events are warped to a reference time under a parameterized motion model, and the parameters are optimized to sharpen the resulting image of warped events \cite{gallego2018unifying,stoffregen2019event}. 
This framework has been extended to optical flow, depth, and ego-motion through unsupervised objectives, globally optimal solvers, and analyses of its recovery conditions \cite{zhu2019unsupervised,peng2022globally,shiba2024secrets,luo2024meshflow,hu2026consistency}. 
Recent learning-based methods further estimate dense optical flow or event-wise normal flow directly from asynchronous observations and improve motion representation through temporally dense feature interactions
\cite{liu2025edcflow,yuan2025normalflow,guo2025joint}.
These methods primarily recover motion by aligning event measurements, but do not explicitly use the estimated motion as a rule for feature propagation in small-target detection networks.

Another line of work embeds propagation directly into event processing. 
Tangentially elongated Gaussian belief propagation exchanges motion information among spatiotemporally related events for incremental optical-flow estimation \cite{sekikawa2023live}. 
MvHeat-DET models event feature interaction as heat conduction and uses a mixture of experts to diffuse information over the representation \cite{wang2025object}. 
Unlike such neighborhood diffusion, PACT uses a local velocity field to advect features directionally, thereby coupling motion estimation with target-feature evolution. 
Motion is therefore not an auxiliary cue in PACT, but an evolution rule that determines how target features are propagated and reinforced.

Supervision expansion has also been studied through pseudo-labeling and temporal propagation.
Generic semi-supervised detectors expand training labels through teacher--student learning, confidence-filtered pseudo-labels, and consistency regularization \cite{liu2021unbiased,xu2021softteacher}. 
LEOD adapts self-training to event detection by producing pseudo boxes for unlabeled event windows and refining them with bidirectional inference and tracking-based post-processing \cite{wu2024leod}. 
These approaches mainly extend object-level annotations or predictions over unlabeled data. 
Our setting focuses on a different temporal relation: frame-synchronous boxes provide discrete observations, whereas PACT operates on a continuous asynchronous event stream.

To bridge these temporal resolutions, our Motion-Consistent Supervision Construction treats neighboring boxes as observations of a continuous target trajectory. 
Trajectory continuity extends their temporal support, and preliminary PACT predictions select candidates that are consistent with the observed event responses. 
This establishes event-level supervision from frame-synchronous annotations without changing the inference pipeline. 
Consequently, motion continuity plays a unified role throughout PACT, with advection consistency guiding feature evolution and trajectory continuity linking discrete annotations to asynchronous events.

\section{Methods}
\label{sec:method}
\subsection{Advection-Consistent Representation}
\label{sec:adv_rep}

Given sparse, asynchronous event streams, informative responses often appear as sparse activations with fragmented temporal support, yet reveal coherent structure when traced over time. 
Responses generated by the same moving target remain mutually alignable when propagated by a consistent local motion field, establishing temporal correspondence across fragmented observations, whereas spurious triggers from background activity quickly lose such consistency. 
This motivates an advection-consistent representation that models feature evolution through local motion transport, without treating the learned feature field as an exactly conserved physical quantity.

We treat the sparse voxel features as samples of a $C$-channel field $u(\mathbf{x},t)$ defined over space and time. 
For a differentiable feature field, the chain rule relates its variation along a target trajectory $\mathbf{x}(t)$ to its temporal and spatial derivatives. The physical motion therefore determines how a feature location is transported, but does not by itself imply that the learned feature value is conserved.
We use advection here as a local physics-inspired approximation: over a short interval, if the target motion is locally smooth and the target-associated latent descriptor changes slowly after motion compensation, then the material derivative of $u$ along the trajectory is small.
Under these conditions, the feature evolution is approximated by the first-order advection equation~\cite{benosman2014event}:
\begin{equation}
\frac{\partial u(\mathbf{x},t)}{\partial t}
+
\mathbf{v}(\mathbf{x},t)\cdot\nabla u(\mathbf{x},t)
\approx 0,
\label{eq:advection}
\end{equation}
where $\mathbf{v}(\mathbf{x},t)$ denotes a local velocity field. 
Along a characteristic curve $\mathbf{x}(t)$ satisfying
$\frac{d\mathbf{x}(t)}{dt}=\mathbf{v}(\mathbf{x}(t),t)$, Eq.~\eqref{eq:advection} gives
\begin{equation}
\frac{d}{dt}u(\mathbf{x}(t),t)\approx 0.
\label{eq:characteristic}
\end{equation}

The network is trained under this constraint, so advection consistency acts as an inductive bias that encourages motion-aligned feature stability.
For a discrete temporal step $\tau$ and locally constant velocity, Eq.~\eqref{eq:characteristic} leads to the following first-order transport operator:
\begin{equation}
T_{\mathbf{v}}(u)(\mathbf{x},t)
=
u(\mathbf{x}-\tau\mathbf{v},t-\tau).
\label{eq:transport}
\end{equation}

Under the same local approximation, advection consistency is evaluated by the deviation between the current feature and its transported prediction. 
We therefore measure the transport residual as:
\begin{equation}
R_{\mathrm{adv}}(\mathbf{x},t)
=
\left\|
u(\mathbf{x},t)
-
T_{\mathbf{v}}(u)(\mathbf{x},t)
\right\|,
\label{eq:adv_residual}
\end{equation}
where $\|\cdot\|$ is a channel-wise discrepancy measure. 
Importantly, $R_{\mathrm{adv}}$ does not assume that the approximation holds everywhere; it measures its local violation.
Throughout the pipeline, $R_{\mathrm{adv}}$ provides a consistency signal. 
Features with smaller residuals receive higher confidence and are propagated more reliably under the estimated local velocity field.

\subsection{Trajectory-Constrained Feature Encoding}
\label{sec:traj_encoding}
 
As illustrated in Fig.~\ref{fig:overall}, the pipeline follows an encoder--decoder architecture with multi-scale sparse processing.
The input is a sparse voxel tensor $\mathrm{X}=\{\mathrm{C},\mathrm{A}\}$, where $\mathrm{C}$ stores voxel indices $(b,x,y,t)$ and $\mathrm{A}$ stores normalized attributes $(\tilde{x},\tilde{y},\tilde{t},p)$ with polarity $p$.
The encoder progressively extracts motion-aware features using four stages of sparse processing, producing a pyramid $\{\mathrm{F}^{i}_{enc}\}_{i=1}^{4}$.
Rather than treating motion priors as an external post-processing step, we impose trajectory consistency inside feature encoding.
At each scale, the representation is shaped to preserve components that remain coherent under transport, so that the subsequent decoding can propagate and connect weak responses more reliably.

\begin{figure}[htbp]
  \centering
  \includegraphics[width=0.32\textwidth]{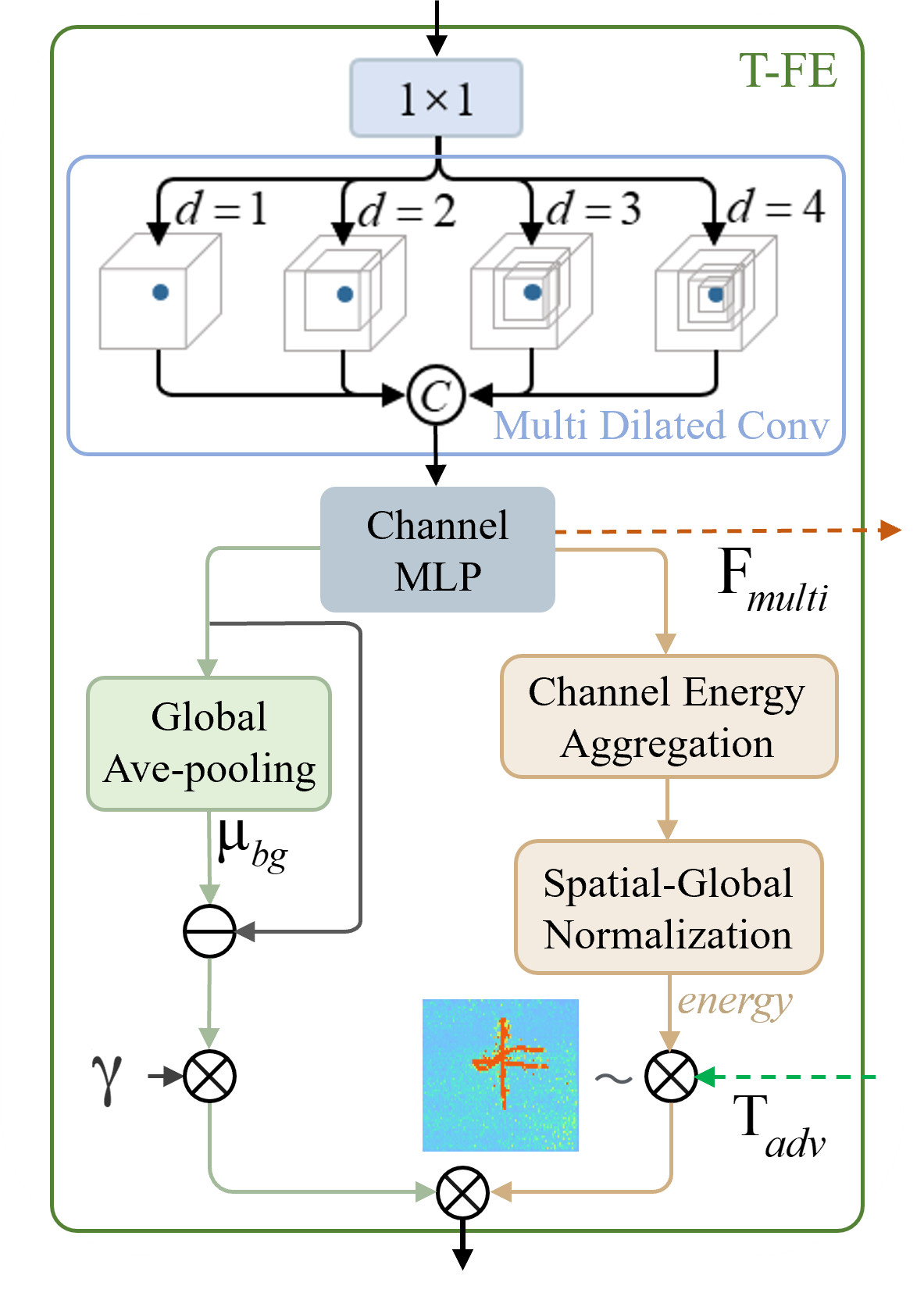}
  \caption{Architecture of the proposed T-FE module. The T-FE module filters and enhances sparse responses under trajectory-consistency guidance.}
  \label{fig:tfe}
\end{figure}

At each scale, as shown in Fig.~\ref{fig:tfe}, T-FE aggregates spatiotemporal context to support transport assessment.
Specifically, we form $\mathrm{F}_{multi}$ via multi-branch sparse convolutions with dilation rates $\mathcal{D}=\{1,2,3,4\}$.
ATC then evaluates transport feasibility on $\mathrm{F}_{multi}$ and outputs participation weights for subsequent propagation.

% At the core is a trajectory-consistency evaluator that predicts a local displacement field and measures the agreement between the observed feature and its transported prediction.
% For each active voxel $i$ with feature $\mathrm{F}_i$, we predict a bounded 2D displacement $\Delta\mathbf{p}_i$ on the spatial grid:
% \begin{equation}
% \Delta\mathbf{p}_{i}=\mathrm{V}_{max}\tanh(\mathrm{MLP}(\mathrm{F}_{i})), \quad \mathbf{p}_{i}^\prime=\mathbf{p}_{i}+\Delta\mathbf{p}_{i},
% \end{equation}
% where $\mathrm{V}_{max}$ limits the maximum displacement for stability.

% Since $\mathbf{p}'_{i}$ is generally off-grid, we obtain $\mathrm{F}_{adv}$ by Gaussian-kernel sampling on the $(x,y)$ lattice with normalized weights.

At the core is a trajectory-consistency evaluator that predicts a local displacement field and measures the agreement between the observed feature and its transported prediction.
For each active voxel $i$ with feature $\mathrm{F}_i$, we predict a bounded 2D displacement $\Delta\mathbf{p}_i$ on the spatial grid:
\begin{equation}
\Delta\mathbf{p}_{i}
=
\mathrm{V}_{max}\tanh(\mathrm{MLP}(\mathrm{F}_{i})),
\qquad
\mathbf{p}_{i}^{\prime}
=
\mathbf{p}_{i}+\Delta\mathbf{p}_{i},
\end{equation}
where $\mathrm{V}_{max}$ limits the maximum displacement for stability.
The displacement $\Delta\mathbf{p}_{i}$ is the discrete counterpart of the local velocity field in Eq.~\eqref{eq:transport}.
For a temporal transport step $\tau$, they are related by
$\Delta\mathbf{p}_{i}=\tau\mathbf{v}_{i}$, where $\mathbf{v}_{i}$ denotes the local velocity at voxel $i$.
Since $\mathbf{p}_{i}^{\prime}$ is generally off-grid, we obtain $\mathrm{F}_{adv}$ by Gaussian-kernel sampling on the $(x,y)$ lattice with normalized weights.

We quantify trajectory consistency using a gating weight $g$ that combines the agreement between $\mathrm{F}_{adv}$ and $\mathrm{F}$ and a mild penalty on large velocities,
\begin{equation}
g
=
\exp\left(
-\frac{\|\mathrm{F}_{adv}-\mathrm{F}\|_{1}}
{\|\mathrm{F}\|_{1}+\varepsilon}
\right)
\odot
\frac{1}
{1+\alpha\left(|v_{x}|+|v_{y}|\right)},
\end{equation}
where $v_{x}$ and $v_{y}$ are the two spatial components of $\mathbf{v}_{i}$.
This weight yields a conservative fusion between the transported prediction and the original observation,
\begin{equation}
\mathrm{T}_{adv}=g\cdot \mathrm{F}_{adv}+(1-g)\cdot \mathrm{F}.
\end{equation}
Intuitively, $g$ acts as a trajectory-consistency score: components that remain stable under transport receive stronger support from the transported prediction, while inconsistent components are prevented from dominating the representation.
We use $\mathrm{T}_{adv}$ and $g$ to constrain encoding at each scale, producing features that are better aligned with the estimated velocity field and thus more amenable to transport-based propagation.

\subsection{Advection-Guided Trajectory Propagation}
\label{sec:adv_propagation}

% \begin{figure*}[hbt!] 
%   \centering
%   \includegraphics[width=0.45\linewidth]{images/A-FR_block.png}
%   \caption{Architecture of the proposed A-FR module. The A-FR module propagates motion semantics along the local velocity field to reconstruct continuous trajectories, while suppressing spurious responses induced by random triggers.}
%   \label{fig:A-FR}
% \end{figure*}
The decoder aims to transform deep motion-aware features into temporally continuous trajectory structures. 
This is challenging in event data because coherent activations are intermittent, and naive upsampling tends to amplify isolated triggers.
We therefore perform decoding as advection-guided propagation by extending features along the velocity field to connect fragmented responses over time, while naturally down-weighting components that do not admit coherent transport.
\begin{figure}[htbp]
  \centering
  \includegraphics[width=0.4\textwidth]{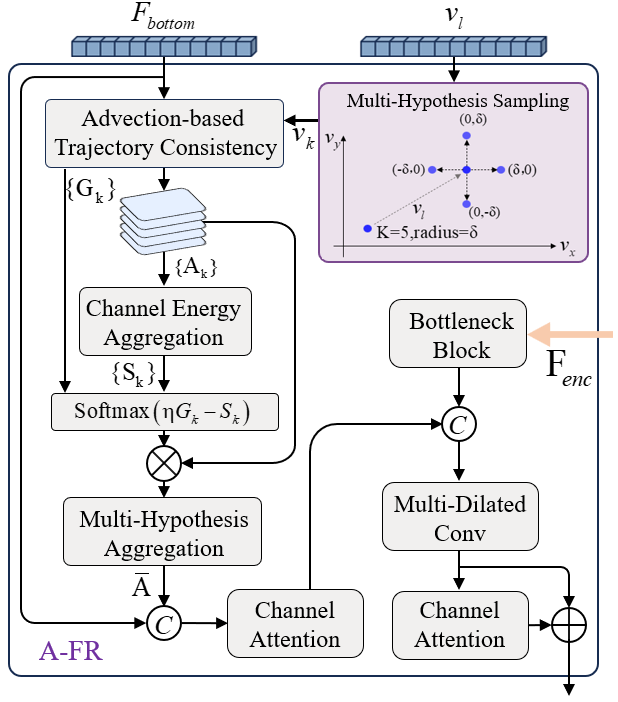}
  \caption{Architecture of the proposed A-FR module, which propagates features along the estimated velocity field to reconstruct continuous trajectories while suppressing incoherent triggers.}
  \label{fig:afr}
\end{figure}

At each decoding stage, as illustrated in Fig.~\ref{fig:afr}, we take the lower-resolution feature $\mathrm{F}_{bottom}$ and the corresponding velocity guidance $\mathbf{v}_{i}$ from the encoder, and perform transport-based alignment.
Because velocity estimation can be uncertain in sparsely activated regions, we form a set of perturbed hypotheses around $\mathbf{v}_{i}$,
\begin{equation}
\mathbf{v}^{k}_{i}=\mathbf{v}_{i}+\boldsymbol{\delta}_{k},
\qquad
k=1,\ldots,K,
\end{equation}
where $\boldsymbol{\delta}_{k}$ are fixed small perturbations.
For each hypothesis, we compute a transported candidate and its trajectory consistency,
\begin{equation}
\{\mathrm{A}_{k},\mathrm{G}_{k}\}=\mathrm{ATC}(\mathrm{F}_{bottom},\mathbf{v}^{k}_{i}),
\end{equation}
where $\mathrm{A}_{k}$ is the transported feature and $\mathrm{G}_{k}$ is the corresponding confidence derived from transport agreement.
To avoid linking trajectories through abnormally high activations, we introduce a magnitude penalty $S_k$ and compute consistency-aware aggregation weights:
\begin{equation}
\pi_{k}=\mathrm{Softmax}\left(\eta\,\mathrm{G}_{k}-\mathrm{S}_{k}\right),
\qquad
\bar{\mathrm{A}}=\sum_{k=1}^{K}\pi_{k}\mathrm{A}_{k}.
\end{equation}
Here $S_k$ is the channel-averaged energy of $\mathrm{A}_k$.

We then combine the aligned feature with the original bottom feature to avoid information loss,
\begin{equation}
\mathrm{F}_{align}=\mathrm{CA}\Big(\mathrm{Concat}(\mathrm{F}_{bottom},\bar{\mathrm{A}})\Big),
\end{equation}
where $\mathrm{CA}$ is a lightweight channel attention.
Finally, we inject the corresponding encoder skip feature $\mathrm{F}_{enc}$ to recover spatial details. 
The skip feature is first compressed by a bottleneck transform, concatenated with $\mathrm{F}_{align}$, and refined by multi-dilated sparse convolutions with a residual connection,
\begin{equation}
\mathrm{F}_{cat} =
\mathrm{Concat}\big(
\mathrm{F}_{align},
\mathrm{Bottleneck}(\mathrm{F}_{enc})
\big), 
\end{equation}
\begin{equation}
\mathrm{F}_{traj} =
\mathrm{CA}\Big(
\mathrm{DConv}_{d}(\mathrm{F}_{cat})
+
\mathrm{F}_{align}
\Big).
\end{equation}
Repeating this process across scales produces a trajectory feature pyramid $\{\mathrm{F}^{i}_{traj}\}_{i=1}^{4}$, whose responses are progressively connected along time by advection-guided transport, yielding temporally coherent trajectory representations for downstream prediction.

\subsection{Learning Objectives}
\label{sec:objectives}
We train the network with a joint objective that combines voxel-level detection supervision and a regularizer on the predicted velocity field,
\begin{equation}
\mathcal{L}=(1-\lambda)\mathcal{L}_{seg}+\lambda\mathcal{L}_{vel},
\end{equation}
where $\lambda$ balances the two terms.
We use binary cross-entropy for $\mathcal{L}_{seg}$ over predicted mask probabilities.

Dense flow annotations are unavailable in typical event settings.
We therefore construct pseudo velocity targets via sparse temporal matching between foreground voxels across nearby time slices.
For a foreground voxel $i$ at time $t$ with center $\mathbf{p}_{i}$, we find the nearest matching voxel $j$ from the same instance at a neighboring time $t'$, and define the pseudo velocity target as
\begin{equation}
\mathbf{v}^{*}_{i}
=
\frac{\mathbf{p}_{j}-\mathbf{p}_{i}}
{t'-t}.
\end{equation}
We supervise the predicted velocity with the Smooth-$\ell_{1}$ loss,
\begin{equation}
\mathcal{L}_{vel}
=
\frac{1}{|\mathcal{V}|}
\sum_{i\in\mathcal{V}}
\mathrm{SmoothL1}
\left(
\mathbf{v}_{i}-\mathbf{v}^{*}_{i}
\right),
\end{equation}
where $\mathcal{V}$ is the set of supervised foreground voxels.
This regularizer stabilizes the learned transport field and improves temporal coherence, while the main supervision remains on the final task output.

When event-level annotations are available, they directly provide the target masks for $\mathcal{L}_{seg}$. For frame-synchronous bounding-box annotations, the corresponding event-level supervision is obtained through the motion-continuity-based formulation introduced in Sec.~\ref{sec:motion_supervision}, while the PACT architecture and optimization objective remain unchanged.

\section{Motion Continuity in Supervision}
\label{sec:motion_supervision}

Frame-synchronous bounding boxes describe target locations at discrete timestamps, while event streams preserve finer temporal information between consecutive observations. 
We exploit target motion continuity to connect these two temporal resolutions and construct event-level supervision from frame-synchronous annotations.
We term the resulting procedure Motion-Consistent Supervision Construction.

An event stream is represented as
\begin{equation}
\mathcal{E}
=
\left\{
e_i=(x_i,y_i,t_i,p_i)
\right\}_{i=1}^{N},
\end{equation}
where $(x_i,y_i)$, $t_i$, and $p_i$ denote the spatial coordinate, timestamp, and polarity of event $e_i$, respectively.
For the $k$-th annotated frame with timestamp $T_k$ and frame rate $f$, we define
\begin{equation}
\mathcal{W}_k
=
\left[
T_k-\frac{1}{2f},
T_k+\frac{1}{2f}
\right),
\qquad
\mathcal{E}_k
=
\left\{
e_i\in\mathcal{E}
\mid
t_i\in\mathcal{W}_k
\right\}.
\end{equation}

Let
\begin{equation}
\mathcal{B}_k=\{b_k^m\}_{m=1}^{M_k},
\qquad
b_k^m=(c_x,c_y,w,h),
\end{equation}
denote the box annotations associated with $\mathcal{W}_k$.
Events located inside an annotated box are initially regarded as candidate foreground events.
The resulting event-level supervision is defined as
\begin{equation}
\label{eq:m_ori}
\widetilde{M}^{ori}_k(e_i)
=
\begin{cases}
1, &
e_i\in\mathcal{E}_k
\ \text{and}\
\exists b_k^m\in\mathcal{B}_k,\,
(x_i,y_i)\in\Omega(b_k^m),
\\
0, & \text{otherwise},
\end{cases}
\end{equation}
where $\Omega(b_k^m)$ denotes the spatial region covered by $b_k^m$.

The frame-synchronous boxes are further linked into short target trajectories.
For each trajectory, we model the motion of the box center as
\begin{equation}
\mathbf{s}_k
=
[c_x,c_y,v_x,v_y]^{\top},
\end{equation}
where $(c_x,c_y)$ denotes the box center and $(v_x,v_y)$ denotes its velocity.
A Kalman filter followed by Rauch--Tung--Striebel (RTS) smoothing estimates the center positions at intermediate temporal locations.
The corresponding box width and height are interpolated from neighboring box observations.
For the $m$-th trajectory, the resulting candidate box at timestamp $T_k$ is represented as
\begin{equation}
\widehat{b}_k^m
=
(\widehat{c}_{x,k}^m,
 \widehat{c}_{y,k}^m,
 \widehat{w}_k^m,
 \widehat{h}_k^m),
\end{equation}
and all candidate boxes at timestamp $T_k$ are collected in $\mathcal{B}^{traj}_k$.

Using the same box-to-event association as in Eq.~(\ref{eq:m_ori}), we obtain the trajectory-supported candidate mask
\begin{equation}
\label{eq:m_traj}
\widetilde{M}^{traj}_k(e_i)
=
\begin{cases}
1, &
e_i\in\mathcal{E}_k
\ \text{and}\
\exists \widehat{b}_k^m\in\mathcal{B}^{traj}_k,\,
(x_i,y_i)\in\Omega(\widehat{b}_k^m),
\\
0, & \text{otherwise}.
\end{cases}
\end{equation}

Trajectory continuity provides temporal support, while PACT further selects candidates consistent with the observed event responses.
We first train a preliminary PACT model using $\widetilde{M}^{ori}$ and denote its foreground prediction as $\mathcal{P}^{(1)}_k(e_i)$.
The corresponding binary foreground mask is defined as
\begin{equation}
\label{eq:m_pred}
\widetilde{M}^{pred}_k(e_i)
=
\mathbb{I}
\left[
\mathcal{P}^{(1)}_k(e_i)\geq\theta
\right],
\end{equation}
where $\theta$ denotes the foreground threshold.

The final event-level supervision is constructed as
\begin{equation}
\label{eq:m_ref}
\widetilde{M}^{ref}_k
=
\widetilde{M}^{ori}_k
\cup
\left(
\widetilde{M}^{traj}_k
\cap
\widetilde{M}^{pred}_k
\right).
\end{equation}

Equation~(\ref{eq:m_ref}) retains the supervision derived from the original box annotations and incorporates additional temporal support when it is supported by both trajectory continuity and the PACT prediction.
The resulting $\widetilde{M}^{ref}$ is used to train the final PACT model.

The entire supervision construction procedure is performed offline and does not alter the inference pipeline.
For evaluation, event-level test annotations are generated directly from the original frame-synchronous boxes using the deterministic box-to-event association in Eq.~(\ref{eq:m_ori}), without trajectory extension or PACT-guided candidate selection.
This provides a fixed evaluation protocol for all methods.

\section{Experiments}
\subsection{Datasets, Metrics, and Implementation Details}

We evaluate PACT on two event-based small object detection datasets: EV-UAV~\cite{chen2025event} and ESOD~\cite{esod}. 
EV-UAV directly provides event-level annotations, while ESOD provides frame-synchronous bounding-box annotations, allowing us to evaluate PACT under two complementary annotation conditions.

\textbf{EV-UAV~\cite{chen2025event}.}
EV-UAV~\cite{chen2025event} provides event streams with event-level annotations, containing 147 sequences and over 2.3M annotated events.
The targets are extremely small, with an average size of $6.8\times5.4$ pixels, and appear under complex backgrounds and challenging illumination.
We follow the official split with 99 training and 24 test sequences.

\textbf{ESOD~\cite{esod}.}
We use the real-world subset of ESOD~\cite{esod}, namely ESOD-real, and denote it as ESOD for simplicity.
ESOD was constructed for event-based small object detection and provides event streams with frame-synchronous bounding-box annotations.
It contains 20 real-world videos captured by a $1280\times720$ event camera, covering controlled rotating-platform motion and irregular trajectories of hand-thrown objects.
We split the 20 videos equally at the video level into 10 training videos and 10 test videos.
All 4\,s samples extracted from the same source video are kept in the same split to avoid temporal overlap between training and testing.
The annotations are provided at 200\,Hz and cover 11 object categories with more than 55,000 bounding boxes.
Following Sec.~\ref{sec:motion_supervision}, the original frame-synchronous annotations are associated with the asynchronous event stream to obtain event-level training supervision.

Each ESOD video is divided into 4\,s event samples.
Within each sample, the temporal interval associated with each annotated box is determined by the frame rate, and events inside the corresponding boxes form the initial supervision $\widetilde{M}^{ori}$ according to Eq.~(\ref{eq:m_ori}).
The resulting foreground regions occupy only $2.32\%$ of the $1280\times720$ sensor plane on average, with a median ratio of $0.98\%$, preserving the sparse small-object characteristics of the original data.

Trajectory-based temporal extension increases the number of box instances from 37,220 to 39,051, yielding 1,831 additional candidates, or an average of 91.55 candidates per video.
Their corresponding event regions form $\widetilde{M}^{traj}$.
The preliminary PACT prediction is binarized as $\widetilde{M}^{pred}$ according to Eq.~(\ref{eq:m_pred}), and the final training supervision $\widetilde{M}^{ref}$ is constructed following Eq.~(\ref{eq:m_ref}).

The supervision construction is performed offline only on the training split.
During inference, all methods directly process the original 4\,s event streams without trajectory extension or PACT-guided candidate selection.
For evaluation, event-level test targets are generated deterministically from the original frame-synchronous boxes using Eq.~(\ref{eq:m_ori}).
Thus, all compared methods are evaluated against the same fixed test annotations.

All compared methods are retrained on the same training split and
evaluated on the same test split of each dataset.
For fairness, they use the same raw event streams, training supervision, test annotations, and evaluation metrics, while retaining their native event representations.

For EV-UAV, the input event streams are sliced into 8\,s windows and voxelized at a temporal resolution of 1\,ms.
For ESOD, the input streams are divided into 4\,s samples, and all methods are evaluated against the same fixed event-level test targets.

We train PACT for 50 epochs using Adam~\cite{kingma2014adam} with an initial learning rate of $10^{-3}$ and a learning-rate decay schedule on an NVIDIA RTX 4060 Ti GPU.
Unless otherwise specified, the hyperparameters are set to $\alpha=0.25$, $\varepsilon=10^{-6}$, $K=5$, $\eta=0.75$, and $\lambda=0.3$, with the perturbation magnitude set to $0.6$.

\begin{table*}[t]
    \centering
    \caption{
        Quantitative comparison of the proposed method with state-of-the-art methods on EV-UAV and ESOD.
        IoU, ACC, and $P_d$ are reported in percentage (\%).
        $F_a$ is reported in units of $10^{-4}$ on EV-UAV and $10^{-2}$ on ESOD.
        \textbf{Bold} and \underline{underlined} values indicate the best and
        second-best results on each dataset, respectively.
    }
    \label{tab:comparison}

    \setlength{\tabcolsep}{4pt}
    \begin{tabular}{l|c|c|c||cccc|cccc|cc}
        \toprule
        \multicolumn{1}{c}{\multirow[c]{2}{*}[-0.3ex]{Methods}}
        & \multicolumn{1}{c}{\multirow[c]{2}{*}[-0.3ex]{Publications}}
        & \multicolumn{1}{c}{\multirow[c]{2}{*}[-0.3ex]{Event Rep.}}
        & \multicolumn{1}{c}{\multirow[c]{2}{*}[-0.3ex]{Temporal}}
        & \multicolumn{4}{c}{EV-UAV}
        & \multicolumn{4}{c}{ESOD}
        & \multirow[c]{2}{*}[-0.4ex]{\#Params.}
        & \multirow[c]{2}{*}{\makecell[c]{Runtime\\[-0.4ex](ms)}}
        \\

        \cmidrule(lr){5-8}
        \cmidrule(lr){9-12}

        \multicolumn{1}{c}{}
        & \multicolumn{1}{c}{}
        & \multicolumn{1}{c}{}
        & \multicolumn{1}{c}{}
        & IoU$\uparrow$
        & ACC$\uparrow$
        & $P_d\uparrow$
        & $F_a\downarrow$
        & IoU$\uparrow$
        & ACC$\uparrow$
        & $P_d\uparrow$
        & $F_a\downarrow$
        & &
        \\
        \midrule

        SSD & ECCV'16 & Event Count & No
        & 25.31 & 28.56 & 26.31 & 486.63
        & 52.41 & 60.82 & 55.36 & 28.40
        & 25.2M & 2113 \\

        Faster R-CNN & TPAMI'16 & Event Count & No
        & 26.93 & 29.68 & 27.39 & 689.68
        & 53.96 & 62.15 & 56.84 & 31.20
        & 41.2M & 3962 \\

        DETR & ICLR'20 & Event Count & No
        & 30.35 & 33.63 & 31.64 & 631.37
        & 59.63 & 68.37 & 63.52 & 22.75
        & 39.8M & 3136 \\

        YOLOv10-S & NIPS'25 & Event Count & No
        & 32.55 & 33.39 & 32.18 & 589.67
        & 56.84 & 64.93 & 61.28 & 24.60
        & 7.3M & 1627 \\
        \midrule

        EMS-YOLO & ICCV'23 & SNN & Yes
        & 36.77 & 42.92 & 50.68 & 112.36
        & 65.49 & 73.18 & 70.42 & 9.85
        & 3.3M & 1229 \\

        Spike-YOLO & ECCV'24 & SNN & Yes
        & 43.94 & 48.26 & 59.62 & 55.38
        & 67.84 & 75.36 & 73.91 & 8.40
        & 69.0M & 1883 \\

        GET & ICCV'23 & Group Token & Yes
        & 40.31 & 48.91 & 60.73 & 46.35
        & 64.09 & 75.10 & 69.65 & 13.70
        & 18.4M & 2168 \\

        RED & NeurIPS'20 & Voxel Grid & Yes
        & 35.99 & 45.54 & 53.76 & 102.27
        & 60.51 & 71.32 & 65.74 & 15.40
        & 24.1M & 3427 \\

        RVT & CVPR'23 & Voxel Grid & Yes
        & 43.21 & 51.38 & 60.35 & 55.68
        & 73.00 & 85.66 & 58.97 & 12.39
        & 9.9M & 1737 \\

        SAST & CVPR'24 & Voxel Grid & Yes
        & 34.31 & 40.22 & 51.21 & 150.32
        & 62.49 & 72.68 & 67.92 & 14.25
        & 18.5M & 3075 \\
        \midrule

        KPConv & ICCV'19 & Points & Yes
        & 48.19 & 57.28 & 68.59 & 16.32
        & 71.78 & 77.17 & 80.18 & 4.53
        & 50.1M & 562 \\

        RandLA-Net & CVPR'20 & Points & Yes
        & 50.32 & 59.29 & 70.56 & 6.95
        & 73.91 & 80.65 & 82.34 & 5.10
        & \textbf{1.2M} & 353 \\

        COSeg & CVPR'24 & Points & Yes
        & 51.89 & 60.93 & 71.32 & 9.21
        & 78.11 & 85.60 & 87.02 & 5.97
        & 23.4M & 364 \\

        EV-SpSegNet & ICCV'25 & Points & Yes
        & \underline{55.18}
        & \underline{65.02}
        & \underline{77.53}
        & \underline{1.63}
        & \underline{84.58}
        & \underline{89.22}
        & \underline{89.37}
        & \textbf{0.82}
        & 4.0M
        & \textbf{36} \\

        \midrule
        \rowcolor{lightgreen}
        \textbf{PACT (Ours)} & -- & Points & Yes
        & \textbf{75.90}
        & \textbf{80.05}
        & \textbf{91.84}
        & \textbf{0.76}
        & \textbf{88.52}
        & \textbf{94.91}
        & \textbf{94.83}
        & \underline{1.84}
        & \underline{2.9M}
        & \underline{58} \\

        \bottomrule
    \end{tabular}%
\end{table*}

\textbf{Evaluation metrics.}
Following the evaluation protocol of EV-UAV~\cite{chen2025event}, we use Intersection over Union (IoU), the benchmark ACC metric, Probability of Detection ($P_d$), and False Alarm Rate ($F_a$).
After thresholding the prediction scores, we accumulate the numbers of true-positive, false-positive, and false-negative events over the test set, denoted by $TP$, $FP$, and $FN$, respectively.
IoU is computed as $TP/(TP+FP+FN)$.
Following the official EV-UAV evaluation protocol~\cite{chen2025event}, ACC is computed as $TP/(TP+FN)$ and therefore corresponds to positive-event recall rather than conventional classification accuracy.
Target-level detection is measured by $P_d=N_{\mathrm{det}}/N_{\mathrm{gt}}$, where $N_{\mathrm{gt}}$ and $N_{\mathrm{det}}$ denote the numbers of ground-truth and successfully detected targets, respectively.
The false-alarm rate is defined as $F_a=N_{\mathrm{fa}}/(N_{\mathrm{frm}}WH)$, where $N_{\mathrm{fa}}$ is the accumulated number of false alarms, $N_{\mathrm{frm}}$ is the number of equivalent temporal frames, and $W$ and $H$ are the sensor width and height, respectively.
Higher IoU, ACC, and $P_d$, together with a lower $F_a$, indicate better performance.
For readability, $F_a$ is reported in units of $10^{-4}$ on EV-UAV and $10^{-2}$ on ESOD.

\subsection{Comparative Experiments}

\begin{figure*}[t]
  \centering
  \includegraphics[width=0.95\textwidth]{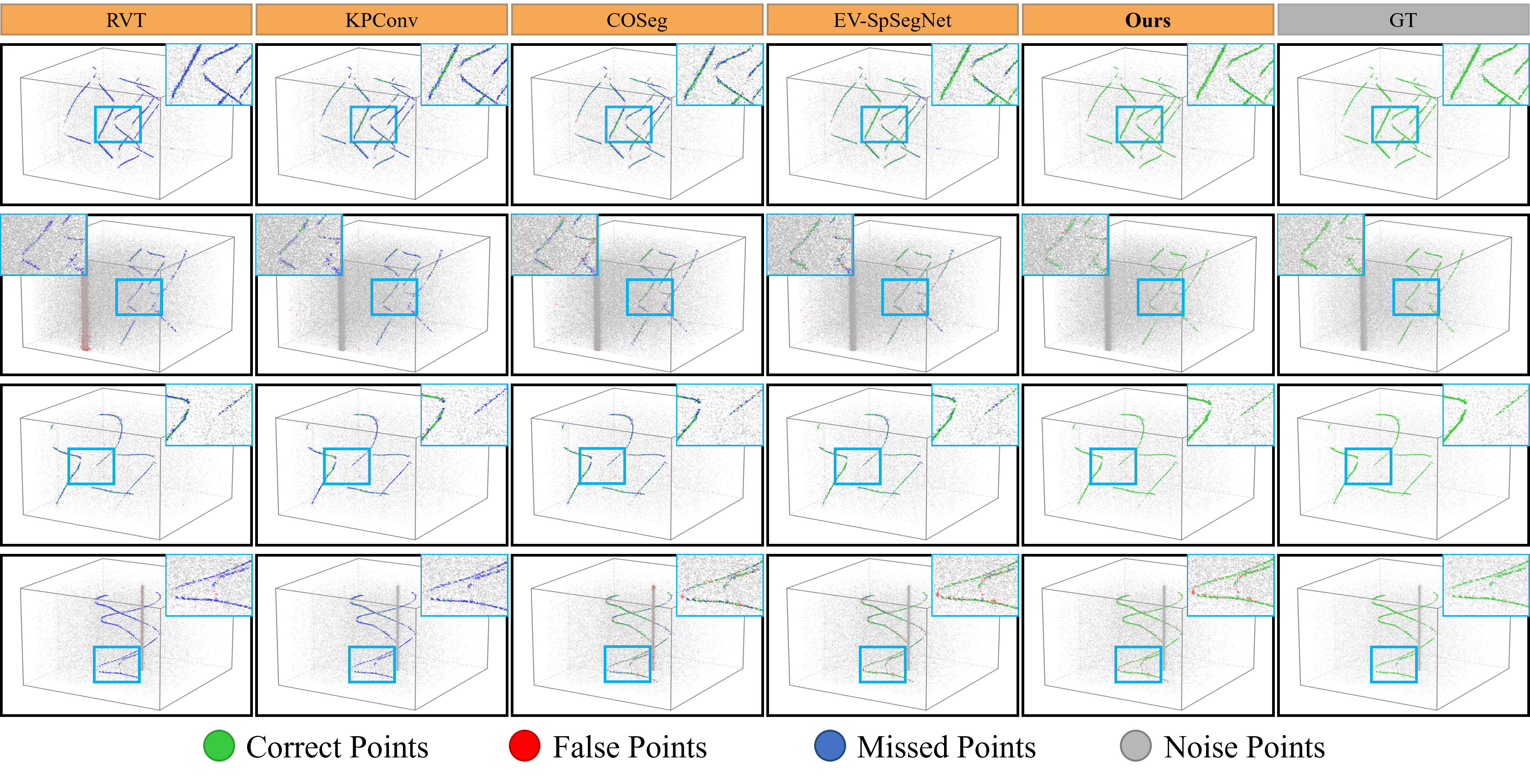}
  \caption{
  Qualitative comparison on EV-UAV.
  Correct detections are marked in green, false detections in red, missed detections in blue, and noise points in gray.
  }
  \label{fig:expersion-vis}
\end{figure*}

\begin{figure*}[t]
  \centering
  \includegraphics[width=0.95\textwidth]{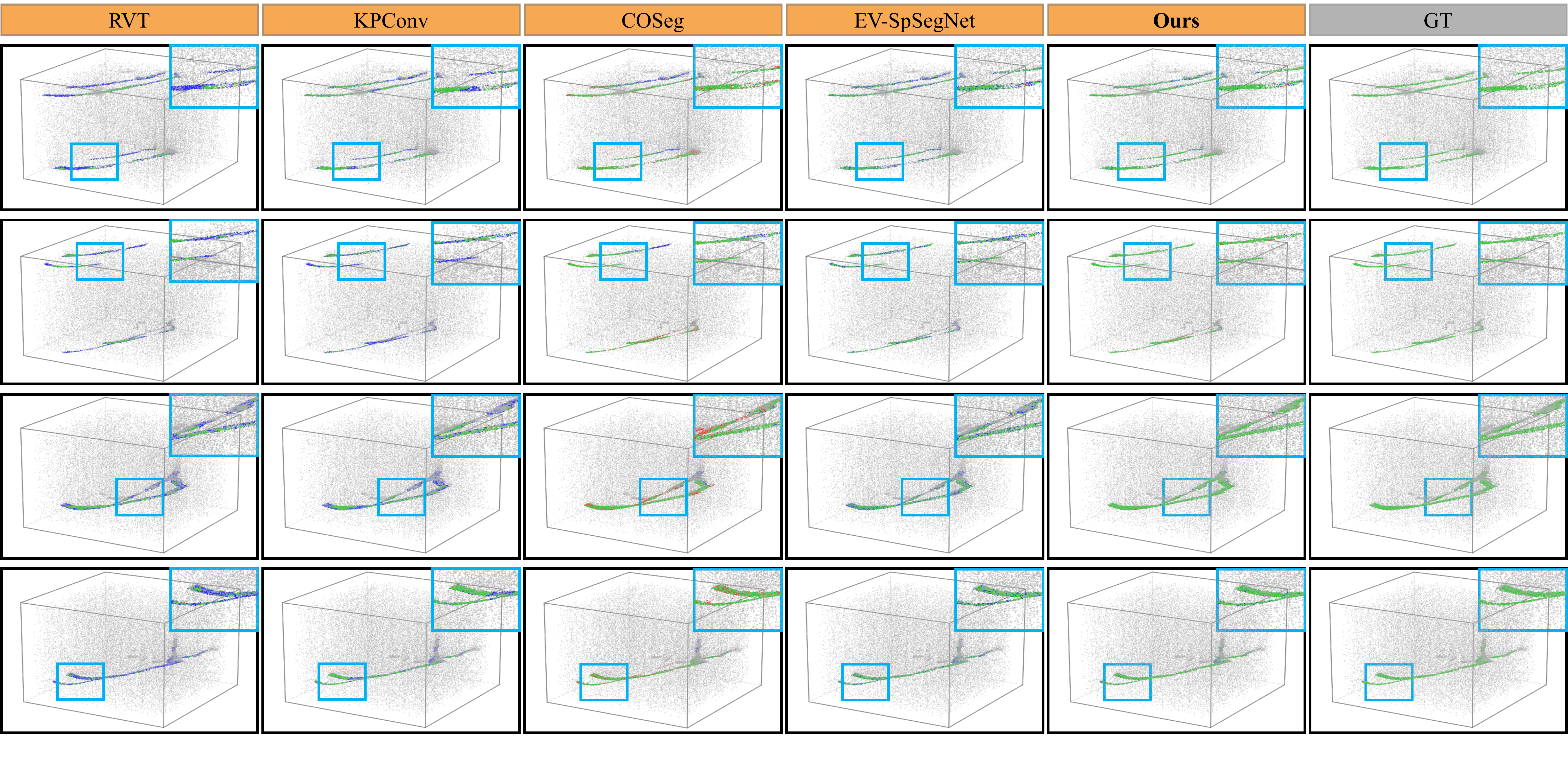}
  \caption{
  Qualitative comparison on ESOD. Correct detections are marked in green, false detections in red, missed detections in blue, and noise points in gray.
  }
  \label{fig:esod-compare}
\end{figure*}

We divide the compared methods into three groups and select representative state-of-the-art methods in each group.
The first group consists of frame-based generic object detectors, including SSD~\cite{liu2016ssd}, Faster R-CNN~\cite{ren2015faster}, Deformable DETR~\cite{zhu2020deformable}, and YOLOv10~\cite{wang2024yolov10}.
The second group covers event-based detection methods, including EMS-YOLO~\cite{su2023deep}, Spike-YOLO~\cite{luo2024integer}, GET~\cite{peng2023get}, RED~\cite{perot2020learning}, RVT~\cite{gehrig2023recurrent}, and SAST~\cite{peng2024scene}.
The third group contains point-based detection methods, including KPConv~\cite{thomas2019kpconv}, RandLA-Net~\cite{hu2020randla}, COSeg~\cite{an2024rethinking}, and EV-SpSegNet~\cite{chen2025event}.
For frame-based methods, the input is an event-count frame aggregated over a 50\,ms time window.
For all compared methods, we keep their native event representations and evaluate them under the same evaluation protocol on each dataset.

\textbf{Quantitative Results.}
Table~\ref{tab:comparison} reports the results on both EV-UAV~\cite{chen2025event} and ESOD~\cite{esod}.
On EV-UAV~\cite{chen2025event}, different methods show clear performance gaps.
Frame-based detectors obtain limited performance, indicating that compressing sparse events into 2D event-count frames weakens the temporal structure of small moving targets.
Event-based detection methods improve temporal modeling, but their detection-oriented outputs remain less effective for fine-grained event-level detection.
Point-based methods better preserve sparse event geometry and therefore achieve stronger performance.
Among all baselines, EV-SpSegNet obtains the best overall results.

PACT achieves the best performance on all EV-UAV~\cite{chen2025event} metrics.
Compared with EV-SpSegNet, PACT improves IoU from 55.18\% to 75.90\%, ACC from 65.02\% to 80.05\%, and $P_d$ from 77.53\% to 91.84\%.
Meanwhile, PACT reduces $F_a$ from 1.63 to 0.76 ($\times10^{-4}$).
These results indicate that advection-consistent transport helps recover weak but motion-consistent event responses while suppressing background activations that do not follow coherent temporal propagation.
PACT uses only 2.9M parameters and runs at 58\,ms per window, showing that the performance gain is achieved with moderate computational cost.

On ESOD, the relative performance trend is generally consistent with that on EV-UAV, while the overall detection performance is higher.
Among the baselines, EV-SpSegNet gives the strongest performance, with IoU of 84.58\%, ACC of 89.22\%, and $P_d$ of 89.37\%.
PACT further raises these metrics to 88.52\%, 94.91\%, and 94.83\%, respectively, showing consistent gains in both event-level target coverage and detection probability.
EV-SpSegNet obtains the lowest $F_a$ on ESOD, while PACT ranks second with $F_a$ of 1.84 ($\times10^{-2}$).
Nevertheless, PACT shows clearer advantages in IoU and $P_d$, indicating more complete target responses under the frame-synchronous annotation setting.
Together with the EV-UAV results, the ESOD results show that the proposed advection-consistent transport remains effective across different sensors, scenes, motion patterns, and annotation conditions.

\textbf{Qualitative Results.}
Fig.~\ref{fig:expersion-vis} and Fig.~\ref{fig:esod-compare} present qualitative comparisons on EV-UAV and ESOD, respectively.
Frame-based methods are not visualized because their event-level performance is substantially weaker and their point-level comparison is less informative.
RVT frequently misses weak targets and produces scattered false detections in cluttered scenes.
Point-based baselines better preserve sparse event structures, but they still suffer from trajectory breaks, incomplete foreground responses, or residual background triggers.
In contrast, PACT produces more continuous and compact target trajectories.
On EV-UAV, its predictions contain fewer fragmented responses and better follow the target motion.
On ESOD, PACT maintains more complete event responses under frame-synchronous box supervision.
These qualitative results are consistent with the quantitative improvements in Table~\ref{tab:comparison}, especially the higher IoU and $P_d$ achieved by PACT on both datasets.

\subsection{Ablation Study}

\begin{table*}[th]
    \centering
    \caption{Ablation study on framework components.}
    \label{tab:ablation_study}
    \setlength{\tabcolsep}{3pt}
    \begin{tabular}{ccc||cccc|cccc|cc}
        \toprule
            \multicolumn{1}{c}{\multirow{2}{*}{T-FE}} 
            & \multicolumn{1}{c}{\multirow{2}{*}{ATC}} 
            & \multicolumn{1}{c}{\multirow{2}{*}{A-FR}}
            & \multicolumn{4}{c}{EV-UAV}
            & \multicolumn{4}{c}{ESOD}
            & \multirow{2}{*}{\#Params.}
            & \multirow{2}{*}{\makecell[c]{Runtime\\(ms)}} \\
            \cmidrule(lr){4-7} \cmidrule(lr){8-11}
            \multicolumn{1}{c}{} & \multicolumn{1}{c}{} & \multicolumn{1}{c}{} &
            IoU~$(\%)\uparrow$ & ACC~$(\%)\uparrow$ & $P_d~(\%)\uparrow$ & \multicolumn{1}{c}{$F_a~(10^{-4})\downarrow$}
            & IoU~$(\%)\uparrow$ & ACC~$(\%)\uparrow$ & $P_d~(\%)\uparrow$ & \multicolumn{1}{c}{$F_a~(10^{-2})\downarrow$}
            & & \\
        \midrule
         &  &  
         & 59.90 & 63.18 & 78.80 & 0.76 
         & 80.36 & 87.52 & 86.71 & 2.41  
         & 2.3M & 23\\
        \checkmark &  &  
         & 66.54 & 69.67 & 84.48 & 0.64 
         & 84.27 & 90.31 & 90.72 & 2.18  
         & 2.6M & 27\\
         & \checkmark &  
         & 55.11 & 69.95 & 83.35 & 4.76 
         & 76.94 & 88.05 & 89.58 & 7.62  
         & 2.4M & 28\\
         &  & \checkmark 
         & 63.26 & 65.34 & 79.97 & 0.37 
         & 82.65 & 88.74 & 87.63 & \textbf{1.12}  
         & 2.5M & 37\\
        \midrule
        \checkmark & \checkmark &  
         & 71.95 & 73.48 & 85.61 & \textbf{0.18} 
         & 86.31 & 92.18 & 91.86 & 1.57 
         & 2.7M & 32\\
        \checkmark &  & \checkmark 
         & 70.55 & 76.04 & 88.76 & 1.54 
         & 86.74 & 93.02 & 92.68 & 2.73  
         & 2.8M & 45\\
        \checkmark & \checkmark & \checkmark 
         & \textbf{75.90} & \textbf{80.05} & \textbf{91.84} & 0.76 
         & \textbf{88.52} & \textbf{94.91} & \textbf{94.83} & 1.84  
         & 2.9M & 58\\
        \bottomrule
    \end{tabular}%
\end{table*}

\textbf{Component-wise Ablation.} 
We evaluate the advection-consistent formulation of PACT in Table~\ref{tab:ablation_study}.
Without an explicit transport mechanism, the baseline cannot reliably preserve weak responses over time and achieves only 59.90\% IoU on EV-UAV and 80.36\% on ESOD.
This indicates that sparse event geometry alone is insufficient to maintain weak but motion-consistent target traces.

Introducing T-FE consistently improves performance on both datasets, showing that motion-aware encoding facilitates the temporal association of weak responses.
In contrast, applying ATC directly to the baseline leads to unstable transport estimation and increases $F_a$ to $4.76\times10^{-4}$ on EV-UAV and $7.62\times10^{-2}$ on ESOD.
A-FR alone suppresses false alarms more effectively, but provides limited improvement in target recovery because reconstruction without a reliable velocity field cannot connect intermittent responses across time.

The three components achieve their full effect only when used jointly.
T-FE first provides motion-aware features, ATC constrains their propagation according to advection consistency, and A-FR reconstructs fragmented responses along the estimated velocity field.
The two-component variants further confirm this dependency: T-FE with ATC strongly suppresses false alarms but lacks sufficient response reconstruction, whereas T-FE with A-FR recovers more foreground events but may propagate inconsistent responses without an explicit transport constraint.
Combining all three components yields the best IoU, ACC, and $P_d$ on both datasets, providing the most favorable balance between target completeness and background suppression.

\textbf{Comparison with Alternative Propagation Mechanisms.}
To determine whether the improvement comes from advection consistency, we compare PACT with three parameter-matched alternatives: Unconstrained Feature Warping (UFW), Temporal Attention (TA), and Learned Offset Propagation (LOP).
UFW retains feature warping but learns the displacement only from the detection objective, TA replaces velocity-guided warping with learned temporal interactions, and LOP retains both learned warping and velocity supervision while removing advection-consistency gating.
All variants use the same backbone and contain the same number of trainable parameters.

\begin{table}[th]
\centering
\caption{Comparison with alternative propagation mechanisms on EV-UAV.}
\label{tab:alternative_propagation}
\setlength{\tabcolsep}{4pt}
\begin{tabular}{c||cccc|c}
\toprule
Method
& IoU$(\%)\uparrow$
& ACC$(\%)\uparrow$
& $P_d(\%)\uparrow$
& $F_a(10^{-4})\downarrow$ 
& \#Params.\\
\midrule

UFW
& 63.70
& 74.67
& 86.90
& 3.07 
& 2.9M \\

TA
& 67.18
& 72.73
& 84.84
& 1.69 
& 2.9M \\

LOP
& \underline{70.36}
& \underline{75.84}
& \underline{87.87}
& \underline{1.35} 
& 2.9M \\

PACT
& \textbf{75.90}
& \textbf{80.05}
& \textbf{91.84}
& \textbf{0.76} 
& 2.9M \\

\bottomrule
\end{tabular}
\end{table}

As shown in Table~\ref{tab:alternative_propagation}, UFW achieves 63.70\% IoU when the displacement is learned solely from the detection objective.
Introducing explicit velocity supervision in LOP raises the IoU to 70.36\% and reduces $F_a$ from $3.07\times10^{-4}$ to $1.35\times10^{-4}$, showing the benefit of motion-guided propagation over unconstrained warping.
Compared with TA, LOP also achieves higher IoU, ACC, and $P_d$, indicating that explicit motion-guided propagation is more effective than generic temporal interaction for sparse target responses.
With the same 2.9M parameters, PACT further improves IoU from 70.36\% to 75.90\%, ACC from 75.84\% to 80.05\%, and $P_d$ from 87.87\% to 91.84\%, while reducing $F_a$ from $1.35\times10^{-4}$ to $0.76\times10^{-4}$.
This final comparison isolates the contribution of advection consistency, showing that it improves the reliability of learned motion propagation beyond feature warping and velocity supervision alone.

\textbf{Robustness of Velocity Supervision.}
We further examine whether $\mathcal{L}_{vel}$ improves robustness when the event observations used for training are corrupted.
Noise is injected into the training event streams at ratios of $\rho=10\%$ and $\rho=20\%$, while all variants are evaluated on the same clean test set.
Each setting is independently trained five times with different random seeds, and we report the mean and standard deviation across the five runs.
The pseudo-velocity targets remain annotation-constrained, since nearest-neighbor matching is restricted to foreground voxels belonging to the same annotated instance across adjacent time slices.
Thus, the injected noise corrupts the observations used for representation learning without introducing unconstrained background or cross-instance correspondences into the auxiliary velocity supervision.

% \begin{table}[th]
% \centering
% \caption{
% Evaluation of $\mathcal{L}_{vel}$ under different noise conditions.
% }
% \label{tab:velocity_noise_ablation}
% \setlength{\tabcolsep}{3pt}
% \begin{tabular}{@{}cccccc@{}}
% \toprule
% Study & Setting & IoU$\uparrow$ & ACC$\uparrow$ & $P_d\uparrow$ & $F_a\downarrow$ \\
% \midrule
% PACT & full  & \textbf{75.90} & \textbf{80.05} & \textbf{91.84} & \textbf{0.76} \\
% Velocity loss & \textit{w/o} $\mathcal{L}_{vel}$ & \underline{73.62} & \underline{78.19} & \underline{90.16} & \underline{0.89} \\
% Input noise & $\rho=10\%$ & 72.76 & 75.18 & 87.29 & 1.00 \\
% Input noise & \textit{w/o} $\mathcal{L}_{vel}$, $\rho=10\%$ & 68.50 & 69.57 & 83.88 & 2.44 \\
% Input noise & $\rho=20\%$ & 71.81 & 73.37 & 86.09 & 2.61 \\
% Input noise & \textit{w/o} $\mathcal{L}_{vel}$, $\rho=20\%$ & 66.47 & 68.75 & 80.96 & 3.29 \\
% \bottomrule
% \end{tabular}
% \end{table}

\begin{table*}[th]
\centering
\caption{
Evaluation of $\mathcal{L}_{vel}$ under different noise conditions on EV-UAV.
Results are reported as mean $\pm$ standard deviation over five independent runs with different random seeds.
}
\label{tab:velocity_noise_ablation}
\setlength{\tabcolsep}{5pt}
\begin{tabular}{@{}cccccc@{}}
\toprule
Study & Setting
& IoU$(\%)\uparrow$
& ACC$(\%)\uparrow$
& $P_d(\%)\uparrow$
& $F_a(10^{-4})\downarrow$ \\
\midrule

PACT & full
& \textbf{75.90} $\pm$ 0.27
& \textbf{80.05} $\pm$ 0.34
& \textbf{91.84} $\pm$ 0.25
& \textbf{0.76} $\pm$ 0.12 \\

Velocity loss & \textit{w/o} $\mathcal{L}_{vel}$
& \underline{73.62} $\pm$ 0.39
& \underline{78.19} $\pm$ 0.46
& \underline{90.16} $\pm$ 0.36
& \underline{0.89} $\pm$ 0.15 \\

Input noise & $\rho=10\%$
& 72.76 $\pm$ 0.48
& 75.18 $\pm$ 0.57
& 87.29 $\pm$ 0.44
& 1.00 $\pm$ 0.18 \\

Input noise & \textit{w/o} $\mathcal{L}_{vel}$, $\rho=10\%$
& 68.50 $\pm$ 0.67
& 69.57 $\pm$ 0.73
& 83.88 $\pm$ 0.62
& 2.44 $\pm$ 0.34 \\

Input noise & $\rho=20\%$
& 71.81 $\pm$ 0.61
& 73.37 $\pm$ 0.69
& 86.09 $\pm$ 0.55
& 2.61 $\pm$ 0.27 \\

Input noise & \textit{w/o} $\mathcal{L}_{vel}$, $\rho=20\%$
& 66.47 $\pm$ 0.82
& 68.75 $\pm$ 0.91
& 80.96 $\pm$ 0.77
& 3.29 $\pm$ 0.51 \\

\bottomrule
\end{tabular}
\end{table*}

As shown in Table~\ref{tab:velocity_noise_ablation}, removing $\mathcal{L}_{vel}$ consistently degrades performance under both clean and noisy training conditions.
The IoU improvement brought by $\mathcal{L}_{vel}$ increases from 2.28 percentage points without training noise to 4.26 and 5.34 percentage points at noise ratios of $10\%$ and $20\%$, respectively.
Moreover, when the noise ratio increases from $0\%$ to $20\%$, the IoU of the full model decreases by 4.09 percentage points, compared with 7.15 percentage points without $\mathcal{L}_{vel}$.
These results show that velocity regularization stabilizes the estimated transport field and becomes increasingly important as the training observations become less reliable.

\subsection{Sensitivity Analysis of Key Hyperparameters}
\label{sec:transport_sensitivity}

\begin{table*}[htbp]
    \centering
    \caption{
    Sensitivity of PACT to the number of transport hypotheses $K$, 
    the maximum displacement bound $\mathrm{V}_{max}$, 
    the velocity penalty coefficient $\alpha$, 
    and the loss weight $\lambda$ on EV-UAV.
    }
    \label{tab:transport_sensitivity}
    \setlength{\tabcolsep}{3pt}
    \begin{tabular}{c||cccc@{\hspace{12pt}}|c||cccc}
        \toprule

        \multicolumn{1}{c||}{-}
        & IoU$(\%)\uparrow$
        & ACC$(\%)\uparrow$
        & $P_d(\%)\uparrow$
        & \multicolumn{1}{c|}{$F_a(10^{-4})\downarrow$}
        & \multicolumn{1}{c||}{-}
        & IoU$(\%)\uparrow$
        & ACC$(\%)\uparrow$
        & $P_d(\%)\uparrow$
        & \multicolumn{1}{c}{$F_a(10^{-4})\downarrow$} \\
        \midrule

        \multicolumn{5}{c}{\textbf{Number of transport hypotheses ($K$)}}
        & \multicolumn{5}{c}{\textbf{Maximum displacement bound ($\mathrm{V}_{max}$)}} \\
        \midrule

        1
        & 72.23 & 74.62 & 87.80 & 1.32
        & 2.5
        & 69.22 & 76.42 & 89.17 & 2.06 \\

        3
        & 74.42 & 79.83 & 91.64 & 1.13
        & 5.0 (\textbf{Ours})
        & \textbf{75.90} & \textbf{80.05}
        & \textbf{91.84} & \textbf{0.76} \\

        5 (\textbf{Ours})
        & \textbf{75.90} & \textbf{80.05}
        & \textbf{91.84} & \textbf{0.76}
        & 7.5
        & 72.11 & 75.26 & 88.11 & 1.33 \\

        7
        & 74.98 & 77.76 & 89.30 & 0.93
        & 10.0
        & 72.38 & 74.09 & 86.85 & 1.45 \\

        \midrule

        \multicolumn{5}{c}{\textbf{Velocity penalty coefficient ($\alpha$)}}
        & \multicolumn{5}{c}{\textbf{Loss weight ($\lambda$)}} \\
        \midrule

        0.1
        & 73.57 & 77.02 & 89.14 & 1.47
        & 0.1
        & 74.88 & 76.75 & 89.56 & 1.96 \\

        0.25 (\textbf{Ours})
        & \textbf{75.90} & \textbf{80.05}
        & \textbf{91.84} & 0.76
        & 0.3 (\textbf{Ours})
        & \textbf{75.90} & \textbf{80.05}
        & \textbf{91.84} & \textbf{0.76} \\

        0.5
        & 75.46 & 77.96 & 89.63 & \textbf{0.58}
        & 0.5
        & 75.50 & 77.94 & 89.87 & 0.90 \\

        \bottomrule
    \end{tabular}
\end{table*}

We study the sensitivity of PACT to four key hyperparameters: the number of perturbed velocity hypotheses $K$ in A-FR, the maximum displacement bound $\mathrm{V}_{max}$ in ATC, the velocity penalty coefficient $\alpha$ in the trajectory-consistency score, and the loss weight $\lambda$ in the joint learning objective.
The parameters $K$ and $\mathrm{V}_{max}$ control the coverage of candidate transport fields, whereas $\alpha$ and $\lambda$ regulate the strength of motion constraints during feature fusion and model optimization, respectively.
All other settings are kept unchanged when varying each parameter.

Table~\ref{tab:transport_sensitivity} reports the results for different values of $K$.
Increasing $K$ from 1 to 5 steadily improves IoU, ACC, and $P_d$, indicating that a limited set of velocity hypotheses is insufficient to account for uncertainty in the estimated motion.
With $K=5$, A-FR can compare multiple transported features and assign larger aggregation weights to those that are more consistent with the observed feature evolution.
Further increasing $K$ to 7 does not yield additional gains.
Instead, the IoU decreases from 75.90\% to 74.98\%, suggesting that excessive hypotheses introduce redundant transported features and weaken the selectivity of the aggregation.
We therefore set $K=5$.

The performance is also sensitive to $\mathrm{V}_{max}$.
When $\mathrm{V}_{max}=2.5$, the bounded displacement is too restrictive to cover some short-term target motions, resulting in an IoU of 69.22\%.
Increasing the bound to 5.0 improves the IoU to 75.90\% and produces the best result across all metrics.
Larger values, including 7.5 and 10.0, lead to consistent performance degradation.
A loose displacement bound increases the chance that Gaussian-kernel sampling includes unrelated activations from nearby clutter, which reduces the reliability of the transported feature.
These results support the use of a moderate displacement bound, and we set $\mathrm{V}_{max}=5.0$ in the final model.

The lower part of Table~\ref{tab:transport_sensitivity} reports the sensitivity to $\alpha$ and $\lambda$.
When $\alpha=0.1$, the penalty on large displacement estimates is relatively weak, leading to lower target recovery performance and a higher false-alarm rate.
Increasing $\alpha$ to 0.25 produces the best IoU, ACC, and $P_d$.
A larger value of $\alpha=0.5$ further reduces $F_a$, but also decreases ACC and $P_d$, indicating that an overly strong velocity penalty may suppress valid target motions together with unstable transport hypotheses.
We therefore use $\alpha=0.25$ to balance target preservation and background suppression.

The model also remains stable under reasonable variations of $\lambda$.
A small value of $\lambda=0.1$ provides insufficient supervision for the estimated velocity field, whereas increasing it to 0.5 slightly reduces the contribution of the primary detection objective.
The setting $\lambda=0.3$ achieves the best overall performance, suggesting that the velocity regularizer is most effective when used as an auxiliary constraint rather than as the dominant learning objective.

\subsection{Robustness to Label Corruption}
\label{sec:foreground_label_corruption}

\begin{table*}[th]
    \centering
    \setlength{\tabcolsep}{3pt}
    \caption{Performance comparison under imperfect supervision on EV-UAV.
    $r_{f\rightarrow b}$ denotes the proportion of foreground events
    relabeled as background during training.
    For each corruption level, the same fixed corrupted annotations are used for all compared methods.
    Values in parentheses report the signed changes relative to complete
    supervision ($r_{f\rightarrow b}=0\%$).
    \textbf{Bold} and \underline{underlined} changes indicate the smallest and second-smallest
    performance degradations, respectively.}
    \label{tab:foreground_label_corruption}
    \begin{tabular}{
    c||!{\hspace{2.5pt}}
    c@{\hspace{0.8pt}}l@{\hspace{4pt}}
    c@{\hspace{0.8pt}}l@{\hspace{4pt}}
    c@{\hspace{0.8pt}}l@{\hspace{4pt}}
    c@{\hspace{0.8pt}}l
    @{\hspace{10pt}}|
    c||!{\hspace{2.5pt}}
    c@{\hspace{0.8pt}}l@{\hspace{4pt}}
    c@{\hspace{0.8pt}}l@{\hspace{4pt}}
    c@{\hspace{0.8pt}}l@{\hspace{4pt}}
    c@{\hspace{0.8pt}}l
    }

        \toprule

        $r_{f\rightarrow b}$
        & \multicolumn{2}{c}{IoU$(\%)\uparrow$}
        & \multicolumn{2}{c}{ACC$(\%)\uparrow$}
        & \multicolumn{2}{c}{$P_d(\%)\uparrow$}
        & \multicolumn{2}{c|}{$F_a(10^{-4})\downarrow$}

        & $r_{f\rightarrow b}$
        & \multicolumn{2}{c}{IoU$(\%)\uparrow$}
        & \multicolumn{2}{c}{ACC$(\%)\uparrow$}
        & \multicolumn{2}{c}{$P_d(\%)\uparrow$}
        & \multicolumn{2}{c}{$F_a(10^{-4})\downarrow$}
        \\
        \midrule

        \multicolumn{9}{c}{\textbf{KPConv}}
        &
        \multicolumn{9}{c}{\textbf{COSeg}}
        \\
        \midrule

        $0\%$
        & 48.19 & {}
        & 57.28 & {}
        & 68.59 & {}
        & 16.32 & {}

        & $0\%$
        & 51.89 & {}
        & 60.93 & {}
        & 71.32 & {}
        & 9.21 & {}
        \\

        $10\%$
        & 39.58 & \chg{-8.61}
        & 43.74 & \chg{-13.54}
        & 54.03 & \chg{-14.56}
        & 21.29 & \chg{+4.97}

        & $10\%$
        & 41.34 & \chg{-10.55}
        & 44.95 & \chg{-15.98}
        & 52.33 & \chg{-18.99}
        & 16.13 & \chg{+6.92}
        \\

        $20\%$
        & 32.24 & \chg{-15.95}
        & 37.37 & \chg{-19.91}
        & 48.87 & \chg{-19.72}
        & 25.56 & \chg{+9.24}

        & $20\%$
        & 33.01 & \chg{-18.88}
        & 35.47 & \chg{-25.46}
        & 45.21 & \chg{-26.11}
        & 22.14 & \chg{+12.93}
        \\

        $30\%$
        & 25.48 & \chg{-22.71}
        & 28.54 & \chg{-28.74}
        & 43.62 & \chg{-24.97}
        & 31.58 & \chg{+15.26}

        & $30\%$
        & 26.93 & \chg{-24.96}
        & 27.35 & \chg{-33.58}
        & 40.05 & \chg{-31.27}
        & 29.60 & \chg{+20.39}
        \\

        \midrule

        \multicolumn{9}{c}{\textbf{EV-SpSegNet}}
        &
        \multicolumn{9}{c}{\textbf{PACT (Ours)}}
        \\
        \midrule

        $0\%$
        & 55.18 & {}
        & 65.02 & {}
        & 77.53 & {}
        & 1.63 & {}

        & $0\%$
        & 75.90 & {}
        & 80.05 & {}
        & 91.84 & {}
        & 0.76 & {}
        \\

        $10\%$
        & 49.29 & \secondchg{-5.89}
        & 54.61 & \secondchg{-10.41}
        & 70.29 & \secondchg{-7.24}
        & 3.35 & \secondchg{+1.72}

        & $10\%$
        & 72.95 & \bestchg{-2.95}
        & 74.55 & \bestchg{-5.50}
        & 86.80 & \bestchg{-5.04}
        & 1.59 & \bestchg{+0.83}
        \\

        $20\%$
        & 43.72 & \secondchg{-11.46}
        & 55.10 & \bestchg{-9.92}
        & 69.21 & \bestchg{-8.32}
        & 4.60 & \secondchg{+2.97}

        & $20\%$
        & 67.26 & \bestchg{-8.64}
        & 69.41 & \secondchg{-10.64}
        & 83.13 & \secondchg{-8.71}
        & 2.64 & \bestchg{+1.88}
        \\

        $30\%$
        & 34.61 & \secondchg{-20.57}
        & 43.43 & \secondchg{-21.59}
        & 63.55 & \secondchg{-13.98}
        & 8.54 & \secondchg{+6.91}

        & $30\%$
        & 62.89 & \bestchg{-13.01}
        & 64.34 & \bestchg{-15.71}
        & 78.58 & \bestchg{-13.26}
        & 4.69 & \bestchg{+3.93}
        \\

        \bottomrule
    \end{tabular}
\end{table*}

The preceding experiments use the original annotations of each dataset.
We further conduct a controlled stress test on EV-UAV to examine the sensitivity of different methods to local foreground-label corruption.
Since EV-UAV provides direct event-level annotations, it offers a clean reference for introducing controlled perturbations.
For each corruption level, we construct a fixed corrupted training set by randomly relabeling $10\%$, $20\%$, or $30\%$ of foreground events as background.
The same corrupted annotations are used for all compared methods, while the input event streams and test annotations remain unchanged.

As shown in Table~\ref{tab:foreground_label_corruption}, increasing the foreground relabeling ratio generally decreases IoU, ACC, and $P_d$, while increasing $F_a$, indicating that foreground-label corruption weakens the supervision of target responses and introduces additional ambiguity during training.
PACT achieves the highest absolute performance under all corruption levels.
At $r_{f\rightarrow b}=30\%$, it still obtains an IoU of $62.89\%$, an ACC of $64.34\%$, and a $P_d$ of $78.58\%$, while maintaining $F_a$ at $4.69\times10^{-4}$.
Compared with the strongest baseline, EV-SpSegNet, PACT improves IoU, ACC, and $P_d$ by 28.28, 20.91, and 15.03 percentage points, respectively, and reduces $F_a$ by $3.85\times10^{-4}$.

Relative to the original supervision, PACT at $r_{f\rightarrow b}=30\%$ shows decreases of 13.01, 15.71, and 13.26 percentage points in IoU, ACC, and $P_d$, respectively, together with an increase of $3.93\times10^{-4}$ in $F_a$.
Although EV-SpSegNet exhibits slightly smaller reductions in ACC and $P_d$ at $r_{f\rightarrow b}=20\%$, PACT still exceeds it by 14.31 and 13.92 percentage points in absolute performance.
Overall, PACT maintains more stable performance as the corruption level increases.

This behavior is consistent with PACT's explicit modeling of spatiotemporal motion consistency.
When some foreground events are incorrectly labeled as background, the remaining valid target events can still establish continuous temporal associations through the advection-consistency constraint, thereby reducing the effect of local label perturbations on the overall target representation.
These results demonstrate that PACT not only achieves superior detection performance under the original annotations, but also maintains reliable target responses under controlled foreground-label corruption.

\subsection{Ablation Study on Motion Continuity in Supervision}

We next evaluate the role of motion continuity in the supervision construction introduced in Sec.~\ref{sec:motion_supervision}.
The three settings in Table~\ref{tab:mask_refinement} progressively introduce box-to-event association, trajectory-based temporal extension, and PACT-guided candidate selection.

\begin{table}[htbp]
    \centering
    \caption{Ablation study of motion-continuity-based supervision construction on ESOD.}
    \label{tab:mask_refinement}
    \setlength{\tabcolsep}{3pt}
    \begin{tabular}{c||cccc}
        \toprule
        \textbf{Training}
        & \multirow{2}{*}{IoU$(\%)\uparrow$}
        & \multirow{2}{*}{ACC$(\%)\uparrow$}
        & \multirow{2}{*}{$P_d(\%)\uparrow$}
        & \multirow{2}{*}{$F_a(10^{-2})\downarrow$} \\
        \textbf{Supervision} & & & & \\
        \midrule
        $\widetilde{M}^{ori}$
        & 85.43 & 90.20 & 90.57 & \textbf{1.53} \\
        
        $\widetilde{M}^{ori}\cup\widetilde{M}^{traj}$
        & 87.13 & 93.96 & 94.12 & 3.91 \\
        
        $\widetilde{M}^{ref}$
        & \textbf{88.52} & \textbf{94.91}
        & \textbf{94.83} & 1.84 \\
        \bottomrule
    \end{tabular}
\end{table}

As shown in Table~\ref{tab:mask_refinement}, training with the initial event-level mask $\widetilde{M}^{ori}$ yields an IoU of 85.43\% and a $P_d$ of 90.57\%.
This setting uses only the event support directly associated with the observed frame-synchronous boxes.
Directly incorporating all trajectory-supported candidates $\widetilde{M}^{traj}$ improves IoU to 87.13\% and $P_d$ to 94.12\%, but increases $F_a$ from $1.53\times10^{-2}$ to $3.91\times10^{-2}$.
The improvement in target-oriented metrics shows that trajectory continuity provides useful temporal support beyond the discrete box observations.
The increase in false alarms also indicates that trajectory support alone does not distinguish candidates equally well according to the current event evidence.

The final supervision $\widetilde{M}^{ref}$ retains only candidates supported by the preliminary PACT foreground mask $\widetilde{M}^{pred}$.
It achieves the best IoU, ACC, and $P_d$ of 88.52\%, 94.91\%, and 94.83\%, respectively, while reducing $F_a$ to $1.84\times10^{-2}$ compared with direct candidate inclusion.
These results show that prediction-guided selection preserves the coverage benefit of trajectory extension while suppressing candidates with weak event support.

The supervision construction is performed offline, and no trajectory extension or prediction-guided selection is executed during inference.
The improvements therefore arise from the training supervision rather than additional test-time processing.

\subsection{Reliability Analysis of Motion-Consistent Supervision Construction}

The preceding ablation verifies the effectiveness of the motion-consistent supervision construction, but does not determine whether the trajectory-supported candidates retained by $\widetilde{M}^{pred}$ are more reliable than the unselected ones.
According to Eq.~(\ref{eq:m_ref}), $\widetilde{M}^{ref}$ incorporates only the candidate regions in $\widetilde{M}^{traj}$ that are supported by $\widetilde{M}^{pred}$.
We therefore evaluate the candidate-selection process from two complementary perspectives: the geometric reliability of the selected candidate boxes and the training utility of the corresponding candidate regions.

\textbf{Geometric Validation of Candidate Boxes.}
We first examine whether the candidate boxes selected by $\widetilde{M}^{pred}$ are geometrically more reliable than the unselected ones.
To construct a controlled validation setting, we sample a subset of boxes from each original annotation sequence and use only the sampled boxes for trajectory extension.
The remaining original boxes are withheld from candidate generation and used exclusively as reference annotations.
We compare all generated candidates with the selected and unselected subsets.
A candidate box is selected when its corresponding event region is supported by $\widetilde{M}^{pred}$.

Geometric reliability is measured by Match Rate, Box IoU, and Center Dist.
Match Rate denotes the proportion of candidate boxes for which a reference box exists at the corresponding timestamp.
For successfully matched candidates, Box IoU measures the average spatial overlap with the reference boxes, while Center Dist. measures the average distance between their centers in pixels.

\begin{table}[htbp]
    \centering
    \caption{Geometric validation of selected and unselected trajectory-supported candidate boxes.}
    \label{tab:trajectory_candidate_verification}
    \setlength{\tabcolsep}{3pt}
    \begin{tabular}{c||ccc}
        \toprule
        \multirow{2}{*}{\textbf{Candidate set}}
        & Matched~$\uparrow$ & Box~IoU~$\uparrow$ & \multirow{2}{*}{Center~Dist.~$\downarrow$}\\
        & $(\%)$ & $(\%)$ &\\
        \midrule
        All candidates
        & 61.50 & 72.88 & 10.84 \\
        \textbf{Unselected candidates}
        & 55.55 & 71.90 & 11.33 \\
        \textbf{Selected candidates}
        & \textbf{72.05} & \textbf{74.22} & \textbf{10.18} \\
        \bottomrule
    \end{tabular}%
\end{table}

As shown in Table~\ref{tab:trajectory_candidate_verification}, the selected candidates achieve a Match Rate of 72.05\%, compared with 55.55\% for the unselected candidates.
Among the matched candidates, selection also increases Box IoU from 71.90\% to 74.22\% and reduces Center Dist. from 11.33 to 10.18 pixels.
Thus, the candidates supported by $\widetilde{M}^{pred}$ are more likely to correspond to annotated target locations and exhibit better spatial agreement with the reference boxes.
The selection therefore does not merely reduce the number of trajectory-supported candidates; it preferentially retains geometrically consistent ones.
This result supports Eq.~(\ref{eq:m_ref}), which incorporates only candidate regions jointly supported by trajectory continuity and the preliminary PACT prediction.

\textbf{Counterfactual Training Utility of Candidate Regions.}
The geometric analysis shows that the candidate boxes supported by $\widetilde{M}^{pred}$ agree more closely with the reference annotations.
We next examine whether the corresponding candidate regions also provide more effective training supervision.
To this end, we compare two counterfactual variants that augment $\widetilde{M}^{ori}$ with either the selected or unselected regions from $\widetilde{M}^{traj}$.

The selected candidate regions are defined as
$\mathcal{R}^{sel}=\widetilde{M}^{traj}\cap\widetilde{M}^{pred}$,
while the unselected regions are
$\mathcal{R}^{unsel}=\widetilde{M}^{traj}\cap(1-\widetilde{M}^{pred})$.
Accordingly, we construct
$\widetilde{M}_{train}^{sel}
=\widetilde{M}^{ori}\cup\mathcal{R}^{sel}
=\widetilde{M}^{ref}$
and
$\widetilde{M}_{train}^{unsel}
=\widetilde{M}^{ori}\cup\mathcal{R}^{unsel}$.

\begin{figure*}[t]
  \centering
  \includegraphics[width=0.95\textwidth]{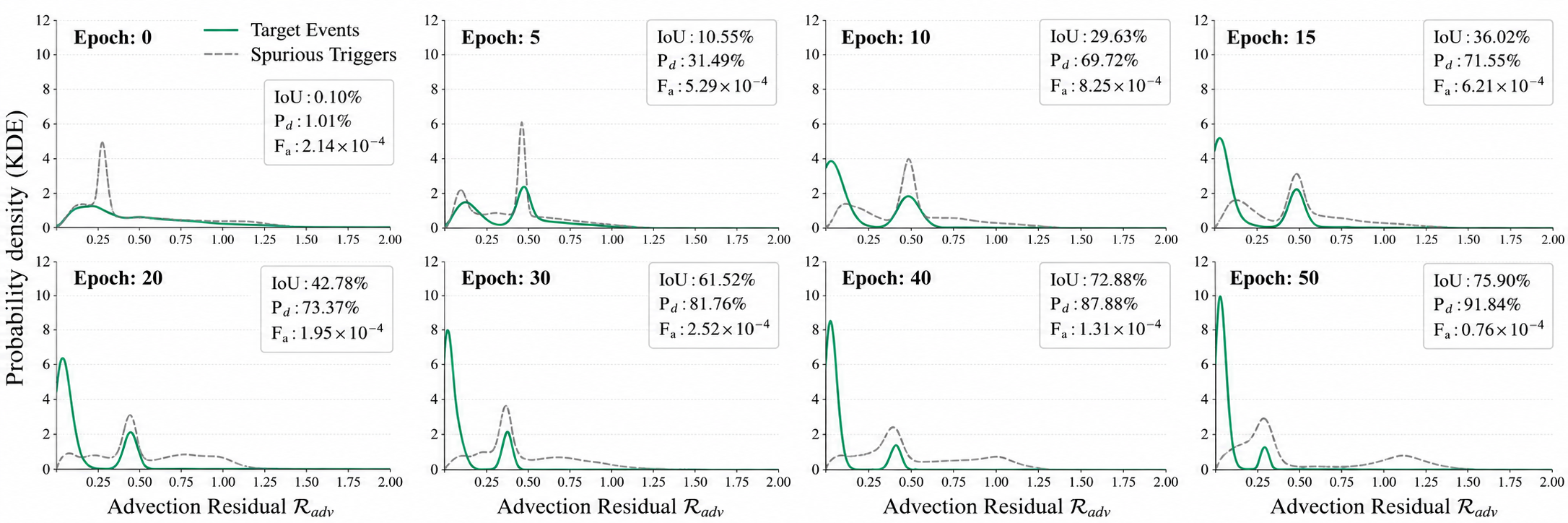}
  \caption{Advection residual density across training stages. Kernel density estimates show the advection residual $R_{\mathrm{adv}}$ for target events and spurious triggers, with the corresponding detection metrics reported next to each stage.}
  \label{fig:exp-res}
\end{figure*}

\begin{table}[htbp]
    \centering
    \caption{Counterfactual comparison of selected and unselected candidate regions on ESOD.}
    \label{tab:refinement_selected_training}
    \setlength{\tabcolsep}{3pt}

    \begin{tabular}{@{}c||cccc@{}}
        \toprule
        \textbf{Training}
        & \multirow{2}{*}{IoU$(\%)\uparrow$}
        & \multirow{2}{*}{ACC$(\%)\uparrow$}
        & \multirow{2}{*}{$P_d(\%)\uparrow$}
        & \multirow{2}{*}{$F_a(10^{-2})\downarrow$} \\
        \textbf{Supervision} & & & & \\
        \midrule
        $\widetilde{M}_{train}^{unsel}$
        & 84.39
        & 90.17
        & 91.31
        & 3.16 \\

        $\widetilde{M}_{train}^{sel}$
        & \textbf{88.52}
        & \textbf{94.91}
        & \textbf{94.83}
        & \textbf{1.84} \\

        \bottomrule
    \end{tabular}
\end{table}

As shown in Table~\ref{tab:refinement_selected_training}, using the selected candidate regions improves IoU from 84.39\% to 88.52\%, ACC from 90.17\% to 94.91\%, and $P_d$ from 91.31\% to 94.83\%, while reducing $F_a$ from $3.16\times10^{-2}$ to $1.84\times10^{-2}$.
Thus, $\widetilde{M}^{pred}$ does not merely control the amount of additional temporal supervision, but distinguishes candidate regions with different training utility.
The selected regions provide more effective temporal support, whereas the unselected regions provide weaker supervision for target recovery.
Together with the geometric validation, these results show that the proposed motion-consistent supervision construction benefits from selectively incorporating candidate regions that are supported by both trajectory continuity and the observed event responses.

\subsection{Advection-Guided Representation Evolution}
\label{sec:exp_transport_emergence}

PACT uses advection consistency to preserve weak, fragmented temporal responses while suppressing triggers that do not support coherent transport. 
A key question is whether this constraint actually reshapes the internal representation, rather than merely improving the final metrics. 
To examine this, we track the distribution of advection residuals during training and test whether foreground responses progressively concentrate at low residuals while background activity remains broadly distributed at higher residuals.

For each checkpoint, we measure the advection residual $R_{\mathrm{adv}}$ defined in Eq.~\eqref{eq:adv_residual} and plot kernel density estimates for foreground (green) and background (gray) responses using ground-truth labels.
Fig.~\ref{fig:exp-res} shows four stages from initialization to convergence, together with the corresponding detection metrics.

At early stages, foreground and background residuals largely overlap, indicating that transport does not yet provide reliable alignment for weak responses. 
As training proceeds, foreground residuals form a sharp peak near zero and separate clearly from the background, whereas background residuals remain broad at higher values. 
A near-zero residual means that the transported prediction agrees with the observation, allowing intermittent target activations to accumulate into coherent temporal traces, while clutter remains in the high-residual regime. 
Overall, the growing separation is consistent with the metric improvement and provides direct evidence that advection consistency stabilizes weak traces under heavy clutter.

\begin{figure}[htbp]
  \centering
  \includegraphics[width=0.95\linewidth]{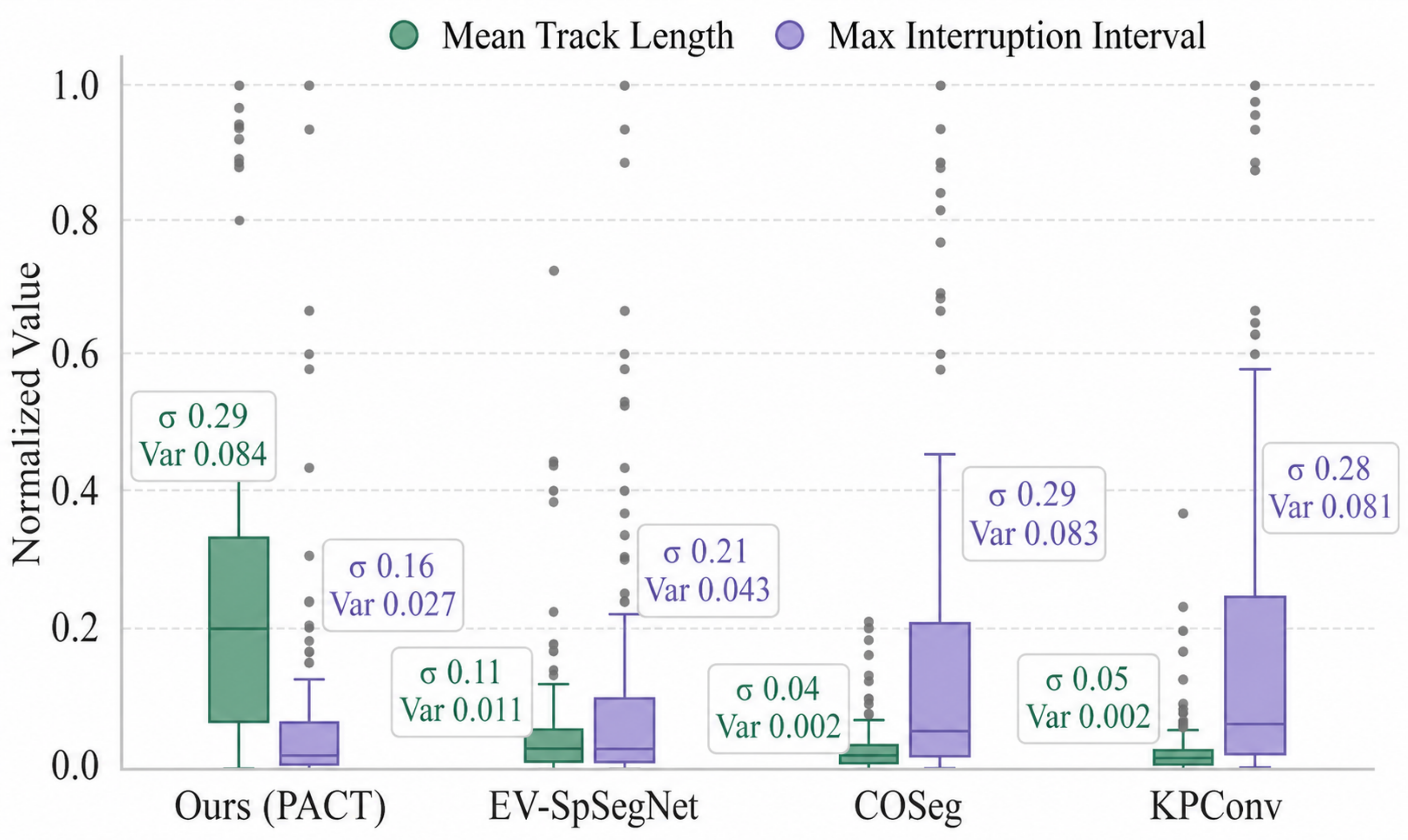}
  \caption{Comparison of temporal continuity statistics across methods on EV-UAV. We report the mean continuous detection length and the maximum interruption interval per target.}
  \label{fig:temporal}
\end{figure}

\subsection{Temporal Continuity Analysis}

To quantitatively evaluate temporal continuity, we analyze the distribution of continuity metrics over all test sequences.
For each target, we convert the frame-wise hit status into a binary hit sequence and compute two complementary measures in Fig.~\ref{fig:temporal}.
The first metric is the mean continuous detection length, defined as the average length of continuous successful detection segments.
The second metric is the maximum interruption interval, defined as the maximum length of consecutive missed detections.
Both metrics are normalized by the ground-truth target duration so that values lie in $[0,1]$, enabling fair comparisons across targets with different temporal extents.

Fig.~\ref{fig:temporal} shows that our method yields stronger temporal continuity than the baselines.
For mean continuous detection length, our method attains a higher median and a distribution shifted toward larger values, whereas the distributions of EV-SpSegNet~\cite{chen2025event}, COSeg~\cite{an2024rethinking}, and KPConv~\cite{thomas2019kpconv} concentrate at smaller values.
This indicates that baseline predictions are frequently fragmented into short segments that appear only when local evidence is strong and break once the evidence weakens.
In contrast, our approach maintains connected detections over longer spans, producing more coherent trajectories.

For the maximum interruption interval, our method achieves a lower mean and reduced dispersion.
For example, the standard deviation decreases from $0.28$ for KPConv~\cite{thomas2019kpconv} to $0.15$ for our method.
These results align with our design motivation.
By modeling advection-based transport, our method preserves temporal connections through advection-consistency constraints, which helps bridge gaps caused by fluctuating event rates rather than relying on transient peaks.

\begin{figure*}[!t]
  \centering
  \includegraphics[width=0.95\textwidth]{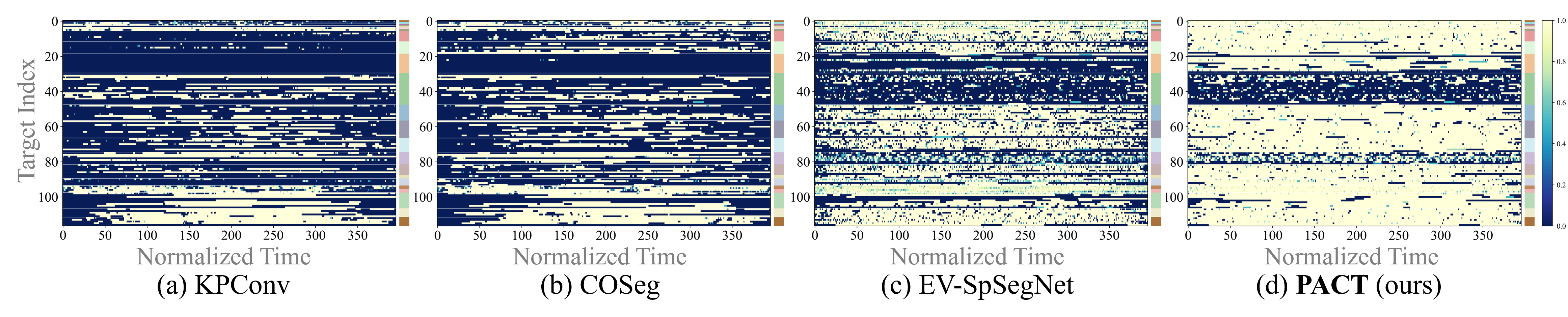}
  \caption{Comparison of temporal continuity visualizations across methods on EV-UAV. We align each target's detection trajectory to a unified time scale and visualize the hit ratio at each time step with color, where dark blue indicates no hit and yellow indicates a higher hit ratio. The right-side color strip groups targets by scene, with each block corresponding to one scenario, which makes it easy to compare continuous detection segments and interruption patterns across methods.}
  \label{fig:temporal_map}
\end{figure*}

Beyond the statistics, Fig.~\ref{fig:temporal_map} provides a complementary visual validation.
We align each target's detection trajectory to the normalized target duration and visualize the frame-wise hit ratio, defined as the fraction of ground-truth target points correctly detected at each frame.
Colors closer to blue indicate fewer hits, while warmer colors indicate more hits.
Across targets and scenes, the baselines often exhibit bursty and intermittent responses, with short high-hit segments separated by frequent low-hit periods.
Our method instead forms longer and more continuous high-hit bands and markedly reduces prolonged low-hit stretches, suggesting that the predictions remain temporally connected rather than driven by brief local spikes.

The 20.72-percentage-point IoU improvement over EV-SpSegNet in Table~\ref{tab:comparison} is consistent with this enhanced temporal integrity.
Longer continuous detections and fewer extended interruptions reduce temporal breakages and fragmented accumulation over time.
As a result, predicted regions evolve more coherently across the sequence and yield more complete masks even when foreground evidence is intermittent.

\begin{figure*}[htbp]
    \centering
    \includegraphics[width=0.92\textwidth]{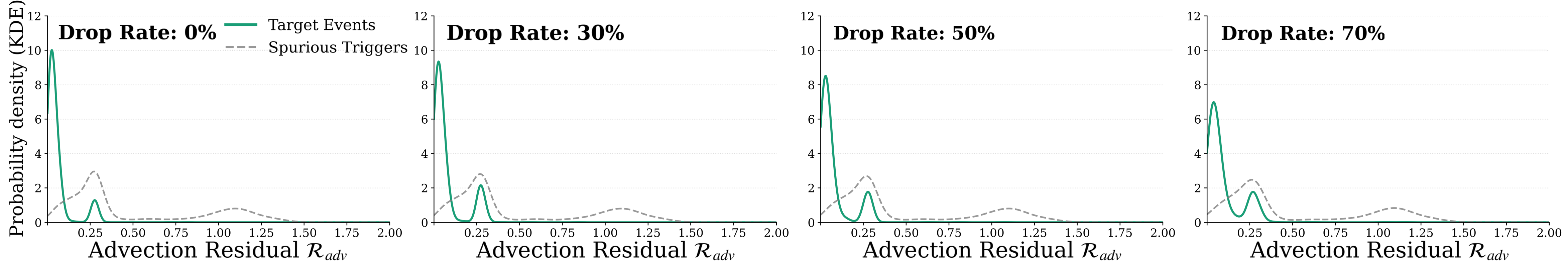}
    \caption{
    Advection residual distributions under event dropping from $0\%$ to $70\%$ on EV-UAV.
    Target events maintain a concentrated residual distribution near zero as the input becomes increasingly sparse, whereas background events remain more broadly distributed.
    The persistent separation indicates that motion-consistent feature transport remains identifiable despite substantial event removal.
    }
    \label{fig:robustness_kde}
\end{figure*}

\subsection{Robustness under Extreme Temporal Sparsity}
\label{sec:temporal_sparsity}

We next evaluate whether the learned advection consistency remains stable when the input event stream becomes severely sparse.
Unlike Sec.~\ref{sec:exp_transport_emergence}, which analyzes the formation of residual separation during training, this experiment fixes the converged model and varies only the density of event observations at inference time.

Specifically, fixed random event-dropping masks with rates of $30\%$, $50\%$, and $70\%$ are applied to the original EV-UAV test streams, without retraining or modifying any inference setting.
The complete event stream is retained as the reference.
For each drop rate, we compute the advection residual and estimate its distribution separately for target and background events according to the ground-truth labels.

As shown in Fig.~\ref{fig:robustness_kde}, target events retain a distinct residual peak near zero under all sparsity levels.
The peak gradually broadens as more events are removed, reflecting the reduced temporal support available for transport estimation.
Nevertheless, its location remains stable even when $70\%$ of the input events are discarded.
This indicates that target-associated features maintain low transport residuals under the estimated velocity field despite substantial event loss.

Background events exhibit a different behavior.
Their residual distributions remain broad and weakly concentrated, since these responses do not admit a stable transport relation over time.
More importantly, the separation between the near-zero target distribution and the dispersed background distribution persists as the event stream becomes increasingly sparse.
The result shows that the discriminative effect of advection consistency is not tied to dense event observations.
PACT continues to identify target responses through their advection consistency even when much of the intermediate temporal evidence is unavailable.

\begin{figure}[htbp]
  \centering
  \includegraphics[width=0.85\columnwidth]{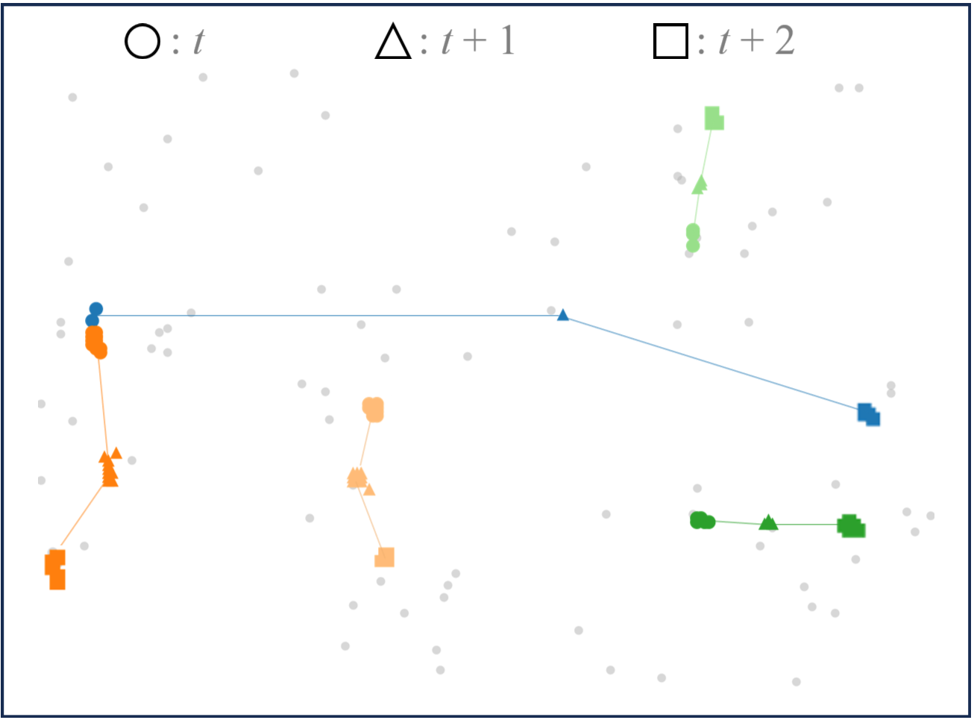}
  \caption{
  Representative multi-target motion over three consecutive frames.
  Marker shape denotes time (circle: $t$, triangle: $t{+}1$, and square: $t{+}2$), while color denotes target identity.
  Co-occurring targets exhibit markedly different displacement magnitudes and directions.
  }
  \label{fig:multi_traj_case}
\end{figure}

\subsection{Multi-Target Motion with Large Velocity Variation}
\label{sec:mechanism_multitraj}

Fig.~\ref{fig:temporal_map} shows that PACT improves temporal continuity in most scenes, whereas its margin over EV-SpSegNet becomes smaller for the scene group around target index $\sim$40.
We analyze this group to identify motion patterns under which first-order advection brings limited additional benefit.

\textbf{Qualitative evidence.}
Fig.~\ref{fig:multi_traj_case} presents a representative three-frame window.
Several targets coexist within the same temporal interval, but their displacement magnitudes and directions differ substantially across target identities.
PACT models short-term feature propagation using a locally constant first-order velocity approximation.
When pronounced motion variation occurs within the same window, sparse observations provide less stable support for local velocity estimation.
Consequently, feature alignment becomes less reliable for some trajectories, which reduces the temporal-continuity gain in this scene group.

\begin{figure}[htbp]
  \centering
  \includegraphics[width=0.95\columnwidth]{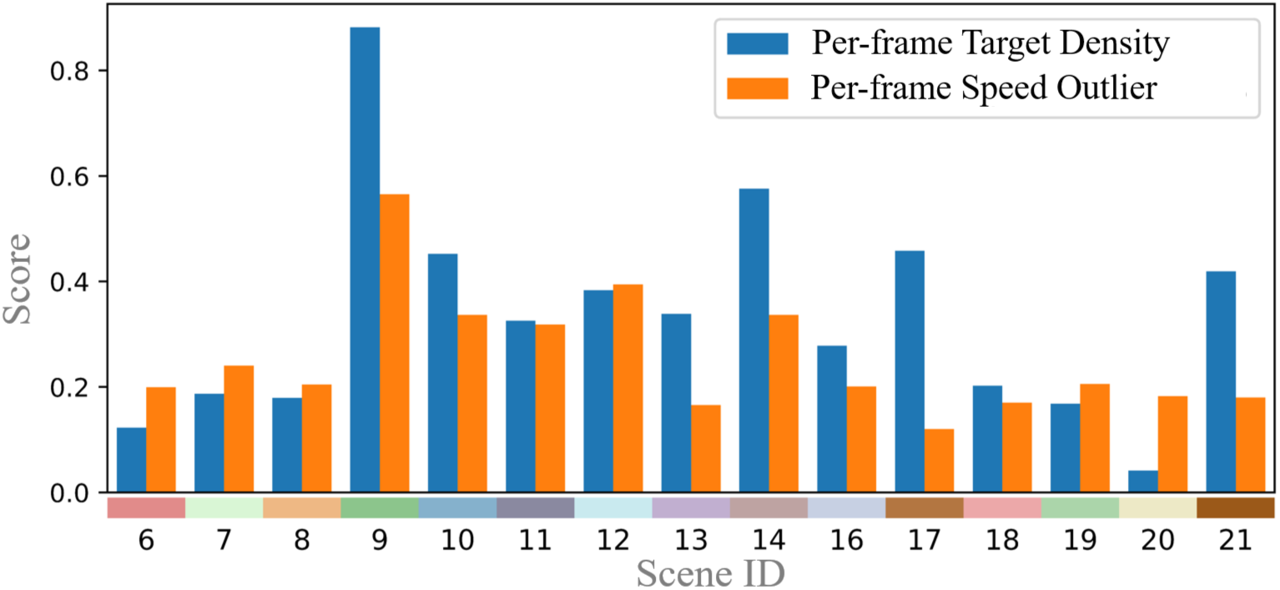}
  \caption{
  Scene-level motion statistics for scenes containing temporally co-occurring targets.
  Per-frame Target Density measures the number of simultaneously active target IDs, while Per-frame Speed Outlier measures the deviation of the fastest targets from the typical motion of the co-occurring targets.
  }
  \label{fig:multi_traj_stats}
\end{figure}

\textbf{Scene-level statistics.}
Fig.~\ref{fig:multi_traj_stats} reports the motion statistics of scenes containing temporally co-occurring targets.
We compute statistics only on scenes with temporal target co-occurrence, and each color block matches a scene group in Fig.~\ref{fig:temporal_map}.
The target-index-$\sim$40 group (Scene~9) exhibits higher \emph{Per-frame Target Density} and the highest \emph{Per-frame Speed Outlier}.
This indicates that a higher target density, together with large velocity differences among co-occurring targets, increases the ambiguity of local velocity estimation and makes the locally constant first-order approximation less reliable for some trajectories.
The statistics agree with the reduced margin in Fig.~\ref{fig:temporal_map} and support the above mechanism.

Overall, the hard cases are characterized by within-window motion inconsistency, especially the presence of fast outliers or abrupt speed changes.
Extending the transport model with time-varying motion may better handle such mixed-motion windows.

\section{Conclusion and Future Work}

In this work, we model event streams as continuously evolving spatiotemporal signals.
Under heavy clutter, weak target responses are difficult to preserve because existing methods lack an explicit propagation mechanism.
PACT addresses this problem by treating event evolution as local feature transport and enforcing advection consistency along an estimated velocity field.
Its T-FE, ATC, and A-FR modules extract, evaluate, and reconstruct motion-consistent responses.
We further extend the same motion-continuity principle to frame-synchronous supervision through Motion-Consistent Supervision Construction.
By treating neighboring boxes as discrete observations of a continuous target trajectory, the proposed strategy establishes temporal correspondence between box annotations and the asynchronous event stream, enabling PACT to operate under frame-synchronous bounding-box annotations.

Experiments on EV-UAV~\cite{chen2025event} and ESOD~\cite{esod} demonstrate consistent improvements in event-level detection and target recovery.
The results under direct event-level annotations and frame-synchronous bounding-box annotations show that PACT remains effective across different annotation conditions.
The residual analysis shows that target responses progressively concentrate in the low-residual region, while background responses remain broadly distributed.
The temporal-continuity and event-dropping experiments further confirm that the learned transport structure remains effective under intermittent responses and severe event sparsity.
For motion-consistent supervision construction, the ablation study shows that trajectory-based temporal extension improves target coverage, while PACT-guided candidate selection provides a better balance between target recovery and false alarms.
The geometric and counterfactual analyses further show that the selected trajectory-supported candidates exhibit stronger spatial consistency and provide more effective training supervision.

The current formulation assumes locally constant first-order motion.
Its effectiveness may decrease when multiple targets exhibit substantially different velocities, or when acceleration and nonlinear motion become dominant.
Future work will investigate time-varying and higher-order transport models, as well as more adaptive uncertainty modeling for establishing reliable temporal correspondence under frame-synchronous supervision.

% ---- Acknowledgment ----
% If the submission is double-blind, remove this section.
% \section*{Acknowledgment}
% The authors would like to thank the anonymous reviewers for their constructive comments.

% ---- References ----
\bibliographystyle{IEEEtran}
\bibliography{refs}

@String(PAMI  = {IEEE Trans. Pattern Anal. Mach. Intell.})

@String(CVPR  = {CVPR})

@String(ICCV  = {ICCV})

@String(ECCV  = {ECCV})

@String(NeurIPS = {NeurIPS})

@String(ICLR = {ICLR})

@String(CVPRW = {CVPRW})

@String(ACMMM = {ACM MM})

@String(TIP = {IEEE Trans. Image Process.})

@article{lichtsteiner2008temporal,
  title   = {A 128{\texttimes}128 120 {dB} 15 {\textmu}s Latency Asynchronous Temporal Contrast Vision Sensor},
  author  = {Lichtsteiner, Patrick and Posch, Christoph and Delbruck, Tobi},
  journal = {IEEE Journal of Solid-State Circuits},
  volume  = {43},
  number  = {2},
  pages   = {566--576},
  year    = {2008}
}

@article{gallego2022survey,
  title   = {Event-Based Vision: A Survey},
  author  = {Gallego, Guillermo and Delbruck, Tobi and Orchard, Garrick and Bartolozzi, Chiara and Taba, Brian and Censi, Andrea and Leutenegger, Stefan and Davison, Andrew J. and Conradt, J{\"o}rg and Daniilidis, Kostas and Scaramuzza, Davide},
  journal = PAMI,
  volume  = {44},
  number  = {1},
  pages   = {154--180},
  year    = {2022}
}

@inproceedings{kim2016realtime,
  title     = {Real-Time {3D} Reconstruction and {6-DoF} Tracking with an Event Camera},
  author    = {Kim, Hanme and Leutenegger, Stefan and Davison, Andrew J.},
  booktitle = ECCV,
  volume    = {9910},
  pages     = {349--364},
  year      = {2016},
}

@article{pan2022high,
  title   = {High Frame Rate Video Reconstruction Based on an Event Camera},
  author  = {Pan, Liyuan and Hartley, Richard and Scheerlinck, Cedric and Liu, Miaomiao and Yu, Xin and Dai, Yuchao},
  journal = PAMI,
  volume  = {44},
  number  = {5},
  pages   = {2519--2533},
  year    = {2022}
}

@article{shariff2024event,
  title   = {Event Cameras in Automotive Sensing: A Review},
  author  = {Shariff, Waseem and Dilmaghani, Mehdi Sefidgar and Kielty, Paul and Moustafa, Mohamed and Lemley, Joe and Corcoran, Peter},
  journal = {IEEE Access},
  volume  = {12},
  pages   = {51275--51306},
  year    = {2024}
}

@inproceedings{Maqueda2018event,
  title     = {Event-Based Vision Meets Deep Learning on Steering Prediction for Self-Driving Cars},
  author    = {Maqueda, Ana I. and Loquercio, Antonio and Gallego, Guillermo and Garc{\'\i}a, Narciso and Scaramuzza, Davide},
  booktitle = CVPR,
  year      = {2018},
  pages     = {5419--5427}
}

@article{lagorce2016hots,
  title   = {{HOTS}: A Hierarchy of Event-Based Time-Surfaces for Pattern Recognition},
  author  = {Lagorce, Xavier and Orchard, Garrick and Galluppi, Francesco and Shi, Bertram E. and Benosman, Ryad B.},
  journal = PAMI,
  volume  = {39},
  number  = {7},
  pages   = {1346--1359},
  year    = {2017}
}

@inproceedings{gehrig2019end,
  title     = {End-to-End Learning of Representations for Asynchronous Event-Based Data},
  author    = {Gehrig, Daniel and Loquercio, Antonio and Derpanis, Konstantinos G. and Scaramuzza, Davide},
  booktitle = ICCV,
  pages     = {5632--5642},
  year      = {2019}
}

@article{rebecq2021high,
  title   = {High Speed and High Dynamic Range Video with an Event Camera},
  author  = {Rebecq, Henri and Ranftl, Ren{\'e} and Koltun, Vladlen and Scaramuzza, Davide},
  journal = PAMI,
  volume  = {43},
  number  = {6},
  pages   = {1964--1980},
  year    = {2021}
}

@inproceedings{zhu2019unsupervised,
  title     = {Unsupervised Event-Based Learning of Optical Flow, Depth, and Egomotion},
  author    = {Zhu, Alex Zihao and Yuan, Liangzhe and Chaney, Kenneth and Daniilidis, Kostas},
  booktitle = CVPR,
  pages     = {989--997},
  year      = {2019}
}

@inproceedings{perot2020learning,
  title     = {Learning to Detect Objects with a 1 Megapixel Event Camera},
  author    = {Perot, Etienne and {de Tournemire}, Pierre and Nitti, Davide and Masci, Jonathan and Sironi, Amos},
  booktitle = NeurIPS,
  volume    = {33},
  pages     = {16639--16652},
  year      = {2020}
}

@inproceedings{gehrig2023recurrent,
  title     = {Recurrent Vision Transformers for Object Detection with Event Cameras},
  author    = {Gehrig, Mathias and Scaramuzza, Davide},
  booktitle = CVPR,
  pages     = {13884--13893},
  year      = {2023}
}

@inproceedings{su2023deep,
  title     = {Deep Directly-Trained Spiking Neural Networks for Object Detection},
  author    = {Su, Qiaoyi and Chou, Yuhong and Hu, Yifan and Li, Jianing and Mei, Shijie and Zhang, Ziyang and Li, Guoqi},
  booktitle = ICCV,
  pages     = {6555--6565},
  year      = {2023}
}

@inproceedings{zhang2022spiking,
  title     = {Spiking Transformers for Event-Based Single Object Tracking},
  author    = {Zhang, Jiqing and Dong, Bo and Zhang, Haiwei and Ding, Jianchuan and Heide, Felix and Yin, Baocai and Yang, Xin},
  booktitle = CVPR,
  pages     = {8801--8810},
  year      = {2022},
}

@inproceedings{schaefer2022aegnn,
  title     = {{AEGNN}: Asynchronous Event-Based Graph Neural Networks},
  author    = {Schaefer, Simon and Gehrig, Daniel and Scaramuzza, Davide},
  booktitle = CVPR,
  pages     = {12371--12381},
  year      = {2022},
}

@inproceedings{bi2019graph,
  title     = {Graph-Based Object Classification for Neuromorphic Vision Sensing},
  author    = {Bi, Yin and Chadha, Aaron and Abbas, Alhabib and Bourtsoulatze, Eirina and Andreopoulos, Yiannis},
  booktitle = ICCV,
  pages     = {491--501},
  year      = {2019}
}

@inproceedings{gallego2018unifying,
  title     = {A Unifying Contrast Maximization Framework for Event Cameras, with Applications to Motion, Depth, and Optical Flow Estimation},
  author    = {Gallego, Guillermo and Rebecq, Henri and Scaramuzza, Davide},
  booktitle = {Proceedings of the IEEE Conference on Computer Vision and Pattern Recognition},
  pages     = {3867--3876},
  year      = {2018}
}

@inproceedings{stoffregen2019event,
  title     = {Event-Based Motion Segmentation by Motion Compensation},
  author    = {Stoffregen, Timo and Gallego, Guillermo and Drummond, Tom and Kleeman, Lindsay and Scaramuzza, Davide},
  booktitle = {Proceedings of the IEEE International Conference on Computer Vision},
  pages     = {7244--7253},
  year      = {2019}
}

@inproceedings{mitrokhin2018event,
  title     = {Event-Based Moving Object Detection and Tracking},
  author    = {Mitrokhin, Anton and Ferm{\"u}ller, Cornelia and Parameshwara, Chethan and Aloimonos, Yiannis},
  booktitle = {Proceedings of the IEEE/RSJ International Conference on Intelligent Robots and Systems},
  pages     = {1--9},
  year      = {2018}
}

@inproceedings{wang2025object,
  title     = {Object Detection using Event Camera: A {MoE} Heat Conduction based Detector and A New Benchmark Dataset},
  author    = {Wang, Xiao and Jin, Yu and Wu, Wentao and Zhang, Wei and Zhu, Lin and Jiang, Bo and Tian, Yonghong},
  booktitle = CVPR,
  pages     = {29321--29330},
  year      = {2025}
}

@inproceedings{sekikawa2023live,
  title     = {Tangentially Elongated Gaussian Belief Propagation for Event-based Incremental Optical Flow Estimation},
  author    = {Sekikawa, Yusuke and Nagata, Jun},
  booktitle = CVPRW,
  pages     = {21940--21949},
  year      = {2023}
}

@inproceedings{mondal2021moving,
  title     = {Moving Object Detection for Event-Based Vision Using Graph Spectral Clustering},
  author    = {Mondal, Anindya and Giraldo, Jhony H. and Bouwmans, Thierry and Chowdhury, Ananda S.},
  booktitle = ICCV,
  pages     = {876--884},
  year      = {2021},
}

@inproceedings{liu2016ssd,
  title     = {{SSD}: Single Shot {MultiBox} Detector},
  author    = {Liu, Wei and Anguelov, Dragomir and Erhan, Dumitru and Szegedy, Christian and Reed, Scott and Fu, Cheng-Yang and Berg, Alexander C.},
  booktitle = ECCV,
  pages     = {21--37},
  year      = {2016},
}

@inproceedings{ren2015faster,
  title   = {Faster {R-CNN}: Towards Real-Time Object Detection with Region Proposal Networks},
  author  = {Ren, Shaoqing and He, Kaiming and Girshick, Ross and Sun, Jian},
  booktitle = NeurIPS,
  volume  = {28},
  year    = {2015}
}

@inproceedings{wang2024yolov10,
  title   = {{YOLOv10}: Real-Time End-to-End Object Detection},
  author  = {Wang, Ao and Chen, Hui and Liu, Lihao and Chen, Kai and Lin, Zijia and Han, Jungong},
  booktitle = NeurIPS,
  volume  = {37},
  pages   = {107984--108011},
  year    = {2024}
}

@misc{zhu2020deformable,
  title  = {Deformable {DETR}: Deformable Transformers for End-to-End Object Detection},
  author = {Zhu, Xizhou and Su, Weijie and Lu, Lewei and Li, Bin and Wang, Xiaogang and Dai, Jifeng},
  year   = {2020},
  eprint = {2010.04159},
  archivePrefix = {arXiv}
}

@inproceedings{mitrokhin2020learning,
  title     = {Learning Visual Motion Segmentation Using Event Surfaces},
  author    = {Mitrokhin, Anton and Hua, Zhiyuan and Ferm{\"u}ller, Cornelia and Aloimonos, Yiannis},
  booktitle = CVPR,
  pages     = {14414--14423},
  year      = {2020}
}

@inproceedings{yang2022querydet,
  title     = {{QueryDet}: Cascaded Sparse Query for Accelerating High-Resolution Small Object Detection},
  author    = {Yang, Chenhongyi and Huang, Zehao and Wang, Naiyan},
  booktitle = CVPR,
  pages     = {13668--13677},
  year      = {2022}
}

@inproceedings{cordone2022object,
  title     = {Object Detection with Spiking Neural Networks on Automotive Event Data},
  author    = {Cordone, Lo{\"i}c and Miramond, Beno{\^\i}t and Thierion, Philippe},
  booktitle = {Proceedings of the International Joint Conference on Neural Networks},
  pages     = {1--8},
  year      = {2022},
}

@inproceedings{luo2024integer,
  title     = {Integer-Valued Training and Spike-Driven Inference Spiking Neural Network for High-Performance and Energy-Efficient Object Detection},
  author    = {Luo, Xinhao and Yao, Man and Chou, Yuhong and Xu, Bo and Li, Guoqi},
  booktitle = ECCV,
  pages     = {253--272},
  year      = {2024},
}

@article{neftci2019surrogate,
  title   = {Surrogate Gradient Learning in Spiking Neural Networks: Bringing the Power of Gradient-Based Optimization to Spiking Neural Networks},
  author  = {Neftci, Emre O. and Mostafa, Hesham and Zenke, Friedemann},
  journal = {IEEE Signal Processing Magazine},
  volume  = {36},
  number  = {6},
  pages   = {51--63},
  year    = {2019}
}

@inproceedings{chen2025event,
    author    = {Chen, Nuo and Xiao, Chao and Dai, Yimian and He, Shiman and Li, Miao and An, Wei},
    title     = {Event-based Tiny Object Detection: A Benchmark Dataset and Baseline},
    booktitle = ICCV,
    year      = {2025},
    pages     = {7209--7218}
}

@misc{kingma2014adam,
  title  = {Adam: A Method for Stochastic Optimization},
  author = {Kingma, Diederik P. and Ba, Jimmy},
  year   = {2014},
  eprint = {1412.6980},
  archivePrefix = {arXiv}
}

@inproceedings{peng2024scene,
  title     = {Scene-Adaptive Sparse Transformer for Event-Based Object Detection},
  author    = {Peng, Yansong and Li, Hebei and Zhang, Yueyi and Sun, Xiaoyan and Wu, Feng},
  booktitle = CVPR,
  pages     = {16794--16804},
  year      = {2024}
}

@inproceedings{peng2023get,
  title     = {{GET}: Group Event Transformer for Event-Based Vision},
  author    = {Peng, Yansong and Zhang, Yueyi and Xiong, Zhiwei and Sun, Xiaoyan and Wu, Feng},
  booktitle = ICCV,
  pages     = {6038--6048},
  year      = {2023}
}

@inproceedings{thomas2019kpconv,
  title     = {{KPConv}: Flexible and Deformable Convolution for Point Clouds},
  author    = {Thomas, Hugues and Qi, Charles R. and Deschaud, Jean-Emmanuel and Marcotegui, Beatriz and Goulette, Fran{\c{c}}ois and Guibas, Leonidas J.},
  booktitle = ICCV,
  pages     = {6411--6420},
  year      = {2019}
}

@inproceedings{hu2020randla,
  title     = {{RandLA-Net}: Efficient Semantic Segmentation of Large-Scale Point Clouds},
  author    = {Hu, Qingyong and Yang, Bo and Xie, Linhai and Rosa, Stefano and Guo, Yulan and Wang, Zhihua and Trigoni, Niki and Markham, Andrew},
  booktitle = CVPR,
  pages     = {11108--11117},
  year      = {2020}
}

@inproceedings{an2024rethinking,
  title     = {Rethinking Few-Shot 3D Point Cloud Semantic Segmentation},
  author    = {An, Zhaochong and Sun, Guolei and Liu, Yun and Liu, Fayao and Wu, Zongwei and Wang, Dan and Van~Gool, Luc and Belongie, Serge},
  booktitle = CVPR,
  pages     = {3996--4006},
  year      = {2024}
}

@inproceedings{zubic2024state,
  title     = {State Space Models for Event Cameras},
  author    = {Zubic, Nikola and Gehrig, Mathias and Scaramuzza, Davide},
  booktitle = CVPR,
  pages     = {5819--5828},
  year      = {2024},
}

@inproceedings{esod,
  author = {Liang, Quanmin and Lu, Jinyi and Li, Qiang and Liu, Shuai and Zhao, Zhihao and Zhao, Yinzheng and Zhang, Wei and Huang, Kai and Tian, Yonghong},
  title = {{ESOD}: Event-Based Small Object Detection},
  year = {2025},
  booktitle = ACMMM,
  pages = {518--527},
}

@misc{eccv2026-arxiv,
  author       = {Guo, Wen and Cai, Fulong and Quan, Wuzhou},
  title        = {Following the Flow: Advection-Consistent Modeling for Event-based Small Object Detection},
  year         = {2026},
  eprint       = {2606.22378},
  archivePrefix = {arXiv},
  note         = {arXiv:2606.22378},
  url          = {https://arxiv.org/abs/2606.22378}
}

@article{ramesh2020dart,
  title   = {{DART}: Distribution Aware Retinal Transform for Event-Based Cameras},
  author  = {Ramesh, Bharath and Yang, Hong and Orchard, Garrick and Le Thi, Ngoc Anh and Zhang, Shihao and Xiang, Cheng},
  journal = PAMI,
  volume  = {42},
  number  = {11},
  pages   = {2767--2780},
  year    = {2020}
}

@article{baldwin2023tore,
  title   = {Time-Ordered Recent Event ({TORE}) Volumes for Event Cameras},
  author  = {Baldwin, R. Wes and Liu, Ruixu and Almatrafi, Mohammed and Asari, Vijayan K. and Hirakawa, Keigo},
  journal = PAMI,
  volume  = {45},
  number  = {2},
  pages   = {2519--2532},
  year    = {2023}
}

@article{li2022asynchronous,
  title   = {Asynchronous Spatio-Temporal Memory Network for Continuous Event-Based Object Detection},
  author  = {Li, Jianing and Li, Jia and Zhu, Lin and Xiang, Xiaowei and Huang, Tiejun and Tian, Yonghong},
  journal = TIP,
  volume  = {31},
  pages   = {2975--2987},
  year    = {2022}
}

@inproceedings{he2026persistence,
  title     = {Towards Persistence: Learning Topological Constraints for Event-based Small Object Detection},
  author    = {He, Shiman and Chen, Nuo and Ying, Xinyi and Luo, Yihang and Shi, Yangsi and Lin, Zaiping and Li, Miao},
  booktitle = CVPR,
  pages={22291--22300},
  year      = {2026}
}

@article{peng2022globally,
  title   = {Globally-Optimal Contrast Maximisation for Event Cameras},
  author  = {Peng, Xin and Gao, Ling and Wang, Yifu and Kneip, Laurent},
  journal = PAMI,
  volume  = {44},
  number  = {7},
  pages   = {3479--3495},
  year    = {2022}
}

@article{shiba2024secrets,
  title   = {Secrets of Event-Based Optical Flow, Depth and Ego-Motion Estimation by Contrast Maximization},
  author  = {Shiba, Shintaro and Klose, Yannick and Aoki, Yoshimitsu and Gallego, Guillermo},
  journal = PAMI,
  volume  = {46},
  number  = {12},
  pages   = {7742--7759},
  year    = {2024}
}

@inproceedings{liu2021unbiased,
  title     = {Unbiased Teacher for Semi-Supervised Object Detection},
  author    = {Liu, Yen-Cheng and Ma, Chih-Yao and He, Zijian and Kuo, Chia-Wen and Chen, Kan and Zhang, Peizhao and Wu, Bichen and Kira, Zsolt and Vajda, Peter},
  booktitle = ICLR,
  year      = {2021}
}

@inproceedings{xu2021softteacher,
  title     = {End-to-End Semi-Supervised Object Detection with Soft Teacher},
  author    = {Xu, Mengde and Zhang, Zheng and Hu, Han and Wang, Jianfeng and Wang, Lijuan and Wei, Fangyun and Bai, Xiang and Liu, Zicheng},
  booktitle = ICCV,
  pages     = {3060--3069},
  year      = {2021}
}

@inproceedings{wu2024leod,
  title     = {{LEOD}: Label-Efficient Object Detection for Event Cameras},
  author    = {Wu, Ziyi and Gehrig, Mathias and Lyu, Qing and Liu, Xudong and Gilitschenski, Igor},
  booktitle = CVPR,
  pages     = {16933--16943},
  year      = {2024}
}

@inproceedings{li2026spike,
  author = {Li, Huaning and Wang, Ziming and Jiang, Runhao and Rui, Yan and Tang, Huajin},
  title         = "{Spike}-driven Discrete Aggregation for Event-based Object Detection",
  booktitle = CVPR,
  pages         = "15135--15144",
  year          = "2026"
}

@inproceedings{sui2026adaptive,
  author = {Sui, Zhipeng and Hao, Haiqing and He, Weihua and Lee, Seng-Hong and Wang, Wenhui},
  title         = "Adaptive Spatial-Temporal Window: Unlocking the Potential of Event Cameras in Heterogeneous Velocity Scenarios",
  booktitle = CVPR,
  pages         = "946--955",
  year          = "2026"
}

@inproceedings{ahmed2025efficient,
  author = {Ahmed, Soikat Hasan and Finkbeiner, Jan and Neftci, Emre},
  title         = "Efficient Event-Based Object Detection: A Hybrid Neural Network with Spatial and Temporal Attention",
  booktitle = CVPR,
  pages         = "13970--13979",
  year          = "2025"
}

@inproceedings{torbunov2025evrtdetr,
  author = {Torbunov, Dmitrii and Ren, Yihui and Ghose, Animesh and Dim, Odera and Cui, Yonggang},
  title         = "{EvRT-DETR}: Latent Space Adaptation of Image Detectors for Event-based Vision",
  booktitle = ICCV,
  pages         = "9812--9821",
  year          = "2025"
}

@inproceedings{dampfhoffer2025graph,
  author = {Dampfhoffer, Manon and Mesquida, Thomas and Joubert, Damien and Dalgaty, Thomas and Vivet, Pascal and Posch, Christoph},
  title         = "Graph Neural Network Combining Event Stream and Periodic Aggregation for Low-Latency Event-based Vision",
  booktitle = CVPR,
  pages         = "6909--6918",
  year          = "2025"
}

@inproceedings{mohammadi2025tespec,
  author = {Mohammadi, Mohammad and Wu, Ziyi and Gilitschenski, Igor},
  title         = "{TESPEC}: Temporally-Enhanced Self-Supervised Pretraining for Event Cameras",
  booktitle = ICCV,
  pages         = "7782--7793",
  year          = "2025"
}

@inproceedings{hamann2025etap,
  author = {Hamann, Friedhelm and Gehrig, Daniel and Febryanto, Filbert and Daniilidis, Kostas and Gallego, Guillermo},
  title         = "{ETAP}: Event-based Tracking of Any Point",
  booktitle = CVPR,
  pages         = "27186--27196",
  year          = "2025"
}

@inproceedings{luo2024meshflow,
  author = {Luo, Xinglong and Luo, Ao and Wang, Zhengning and Lin, Chunyu and Zeng, Bing and Liu, Shuaicheng},
  title         = "Efficient Meshflow and Optical Flow Estimation from Event Cameras",
  booktitle = CVPR,
  pages         = "19198--19207",
  year          = "2024"
}

@article{benosman2014event,
  author={Benosman, Ryad and Clercq, Charles and Lagorce, Xavier and Ieng, Sio-Hoi and Bartolozzi, Chiara},
  journal={IEEE Transactions on Neural Networks and Learning Systems}, 
  title={Event-Based Visual Flow}, 
  year={2014},
  volume={25},
  number={2},
  pages={407--417},
 }

@inproceedings{hu2026consistency,
    author    = {Hu, Rui and Wu, Song and Yang, Wen and Wu, Jinjian},
    title     = {From Contrast to Consistency: Rethinking Event-based Continuous-Time Optical Flow Estimation},
    booktitle = CVPR,
    year      = {2026},
    pages     = {15125--15134}
}

@inproceedings{shan2026sdtrack,
    author    = {Shan, Yimeng and Ren, Zhenbang and Wu, Haodi and Wei, Wenjie and Zhu, Rui-Jie and Wang, Shuai and Zhang, Dehao and Xiao, Yichen and Zhang, Jieyuan and Shi, Kexin and Wang, Jingzhinan and Eshraghian, Jason K. and Qu, Haicheng and Zhang, Malu},
    title     = {SDTrack: A Baseline for Event-based Tracking via Spiking Neural Networks},
    booktitle = CVPR,
    year      = {2026},
    pages     = {36245--36254}
}

@inproceedings{hua2026border,
    author    = {Hua, Zhiyuan and Ferm\"uller, Cornelia and Aloimonos, Yiannis},
    title     = {Moving Border Ownership for Event-based Motion Segmentation},
    booktitle = CVPR,
    year      = {2026},
    pages     = {37043--37052}
}

@inproceedings{yuan2025normalflow,
    author    = {Yuan, Dehao and Burner, Levi and Wu, Jiayi and Liu, Minghui and Chen, Jingxi and Aloimonos, Yiannis and Ferm\"uller, Cornelia},
    title     = {Learning Normal Flow Directly From Events},
    booktitle = ICCV,
    year      = {2025},
    pages     = {7969--7979}
}

@inproceedings{liu2025edcflow,
    author    = {Liu, Daikun and Cheng, Lei and Wang, Teng and Sun, Changyin},
    title     = {EDCFlow: Exploring Temporally Dense Difference Maps for Event-based Optical Flow Estimation},
    booktitle = CVPR,
    year      = {2025},
    pages     = {1984--1993}
}

@inproceedings{guo2025joint,
    author    = {Guo, Shuang and Hamann, Friedhelm and Gallego, Guillermo},
    title     = {Unsupervised Joint Learning of Optical Flow and Intensity with Event Cameras},
    booktitle = ICCV,
    year      = {2025},
    pages     = {7980--7989}
}

@article{zhang2025deoe,
  author={Zhang, Haitian and Xu, Chang and Wang, Xinya and Liu, Bingde and Hua, Guang and Yu, Lei and Yang, Wen},
  journal=PAMI, 
  title={Detecting Every Object From Events}, 
  year={2025},
  volume={47},
  number={8},
  pages={7171--7178},
  }

@article{duan2025eventaid,
  author={Duan, Peiqi and Li, Boyu and Yang, Yixin and Lou, Hanyue and Teng, Minggui and Zhou, Xinyu and Ma, Yi and Shi, Boxin},
  journal=PAMI, 
  title={EventAid: Benchmarking Event-Aided Image/Video Enhancement Algorithms With Real-Captured Hybrid Dataset}, 
  year={2025},
  volume={47},
  number={8},
  pages={6959--6973},
}

@article{continuous_time_segmentation,
  author={Zhu, Lin and Chen, Xianzhang and Wang, Lizhi and Wang, Xiao and Tian, Yonghong and Huang, Hua},
  journal=PAMI, 
  title={Continuous-Time Object Segmentation Using High Temporal Resolution Event Camera}, 
  year={2025},
  volume={47},
  number={2},
  pages={807--824},
  }

\end{document}